\pdfoutput=1
\documentclass[10pt,twocolumn,letterpaper]{article}
\usepackage[pagenumbers]{cvpr}

\makeatletter
\@ifpackageloaded{lineno}{%
  \@ifpackagelater{lineno}{2026/02/16}{%
    \@ifpackagelater{lineno}{2026/02/28}{}{%
      \RemoveFromHook{build/column/before}[lineno]
      \AddToHook{build/column/after}[lineno]{%
        \setbox\@outputbox\vbox to\ht\@outputbox{%
          \boxmaxdepth\@maxdepth
          \protected@write\@auxout{}{%
            \string\def\string\@LN@column{\if@firstcolumn1\else2\fi}%
          }%
          \unvbox\@outputbox
        }%
      }%
    }%
  }{}%
}{}%
\makeatother

\usepackage{tikz}

\usepackage{colortbl}

\definecolor{cvprblue}{rgb}{0.21,0.49,0.74}
\usepackage[pagebackref,breaklinks,colorlinks,allcolors=cvprblue]{hyperref}
\def\confName{CVPR}
\def\confYear{2027}
\title{Just-in-Time Worlds: An Agentic World Model That Grows Where You Go}
\author{
Canyu Zhao\textsuperscript{1,2,*}\quad Xunzhi Xiang\textsuperscript{2,3,*}\quad Zhu Yu\textsuperscript{2,*}\quad Wenbo Hu\textsuperscript{2,\dag}\\
Kunhao Liu\textsuperscript{2}\quad Hao Chen\textsuperscript{1}\quad Mingyu Liu\textsuperscript{1}\quad Weijie Wang\textsuperscript{1}\quad Hua Geng\textsuperscript{1}\\
Duochao Shi\textsuperscript{1}\quad Liyang Li\textsuperscript{1}\quad Ying Shan\textsuperscript{2}\quad Chunhua Shen\textsuperscript{1}\\[5pt]
{\normalsize \textsuperscript{1}Zhejiang University\quad \textsuperscript{2}Tencent ARC Lab\quad \textsuperscript{3}Nanjing University}\\[3pt]
{\small \textsuperscript{*}Equal contribution.\quad \textsuperscript{\dag}Project lead.}
}
\begin{document}
\makeatletter
\g@addto@macro\@maketitle{\vspace{-24pt}
\begin{center}
    \captionsetup{hypcap=false}
    \includegraphics[width=\textwidth]{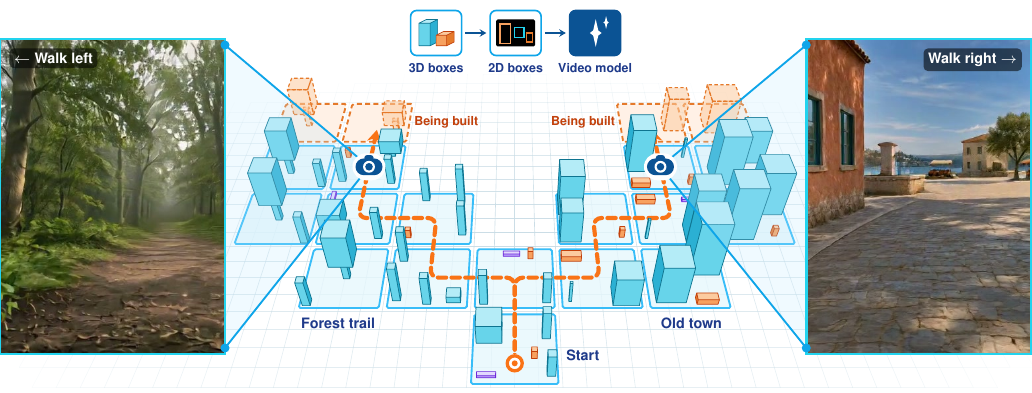}
    \captionof{figure}{\textbf{A world that grows where you go.} JiT-World builds the world just in time as the user explores. Agents lay out each new region with 3D boxes before the user arrives, and a video model renders the view from these boxes.}
    \label{fig:teaser}
\end{center}
}
\makeatother
\maketitle
\begingroup
\renewcommand{\thefootnote}{}
\begin{NoHyper}
\footnotetext{Work done during Canyu Zhao's internship at Tencent ARC Lab.}
\end{NoHyper}
\endgroup
\begin{abstract}
We aim for a world that is not authored in advance but grows wherever the user goes. Such a just-in-time world must create new regions before the user arrives, respond to interactions, and keep evolving outside the current view. Video models generate realistic detail but keep no explicit world state to preserve such changes, whereas coding agents can build and update explicit worlds but cannot practically model every surface and motion in real time. Combining the two requires an interface that agents can construct fast enough to stay ahead of the user and video models can learn from, yet existing proxies such as coarse meshes are slow to build online and costly to pair with real videos for training. Our key insight is that agents only need to specify object-level spatial intent, leaving detailed geometry, appearance, and motion to video priors. Based on this insight, we propose Just-in-Time Worlds (JiT-World), an agentic world model that connects coding agents and a streaming video model through 2D boxes. Agents build 3D box layouts and programs for non-player characters (NPCs) on demand, and a world engine executes them and projects the boxes into 2D under the user's camera. The video model generates each clip from these 2D boxes together with past clips retrieved by camera pose. Because 2D boxes can be tracked from in-the-wild videos, the video model learns this interface without expensive paired 3D annotations or scene reconstruction. Experiments show that JiT-World brings on-demand world construction, persistent user and NPC interaction, and out-of-sight dynamics into one continuously explorable world, which neither video models nor coding agents achieve alone. By delegating world construction and behavior to coding agents and visual realization to video models, JiT-World can directly benefit from future progress in both, with stronger agents building richer and more interactive worlds and stronger video models rendering them more realistically. Homepage: \url{https://volcverse.github.io/JiT-World}.
\end{abstract}

\section{Introduction}
\label{sec:introduction}
Video world models offer a route to playable games and interactive simulators. Recent advances in visual quality, streaming generation, memory, and geometric consistency make generated environments increasingly responsive and coherent~\cite{oasis2024,worldplay2025,matrixgame2026}. We aim for a world that is not authored in advance but grows wherever the user goes. Such a just-in-time world must create each new region before the user reaches it, preserve the consequences of user and non-player character (NPC) actions, and keep evolving outside the current view.

Meeting these requirements is challenging for three reasons. First, video models keep no explicit world state. Memory mechanisms can recall past observations~\cite{worldplay2025,matrixgame2026}, but an object moved while out of view leaves no observation to recall. Second, LLM coding agents can build and update explicit 3D worlds and compose executable behavior~\cite{scenecraft2024,scenesmith2026}, yet modeling every surface and motion in real time becomes impractical as the world expands, particularly for foliage, fluids, and complex character interactions. These complementary strengths suggest a division of responsibilities, in which agents and a world engine maintain what exists and how it changes, while a video model generates its detailed visual realization.

Finally, agents and the video model need an interface that suits a just-in-time world. Existing methods connect executable scenes to video generation through coarse meshes, depth maps, or semantic maps~\cite{scenecraft2024,codeworldmodel2026,scenegenesis2026,magpie2026}, which fit this setting poorly in three ways. Writing mesh geometry slows construction when new regions and interactions must be ready as the user arrives. Fine interactions need detailed shapes and articulated motion that agents cannot reliably specify, so the generated video inherits the limitations of agent-built geometry. Training the video model also requires paired proxies and videos at scale, but aligned meshes and videos are scarce, and depth or semantic maps still need scene geometry to be rendered.

Our key insight is that agents only need to specify object-level spatial intent, leaving detailed geometry, appearance, and motion to video priors. A box expresses this intent with a few numbers per object, so agents can write boxes quickly enough to stay ahead of the user. Based on this insight, we propose \emph{Just-in-Time Worlds} (JiT-World), an agentic world model that connects coding agents and a streaming video model through 2D boxes (\cref{fig:teaser}). Specifically, each entity in the world has a persistent identity, a semantic description, and a 3D bounding box. A construction agent plans new regions as users explore, and LLM-driven NPC agents compose programs from their character profiles, observations, and execution histories. A world engine executes these programs together with user actions, retains their consequences even outside the current view, and projects the 3D boxes into 2D boxes under the user's camera. The video model then generates each clip from these 2D boxes, text descriptions, and past clips retrieved by camera pose.

In contrast to proxy-based approaches that render predefined scenes such as MagPie~\cite{magpie2026}, JiT-World builds its world while the user explores and lets agents keep changing it. Boxes address all three limitations of existing proxies. The underlying 3D boxes are much cheaper for agents to build than meshes, so new regions are ready before the user arrives and new interactions are prepared several times faster than with coarse meshes. Because boxes leave shape and motion to the video model, fine interactions no longer depend on how well agents can model them. Their 2D projections can also be tracked from in-the-wild videos, so the video model learns this interface without expensive paired 3D annotations or scene reconstruction.

Qualitative results show that JiT-World supports open-ended exploration and interactions, such as folding a towel or handing a cup to another person, without constructing detailed assets for each interaction (\cref{fig:qualitative}). Compared with five video-generation baselines, JiT-World follows the specified object motion most closely, achieving the highest IoU, action-completion rating, and visual-quality rating (\cref{tab:renderer_comparison}). Boxes remove the boundary wait that coarse meshes incur when the user enters a new region (\cref{fig:box_vs_mesh}). The generated video shows NPCs at their updated positions when the camera returns (\cref{fig:oos_dynamics}).

In summary, our contributions are as follows.
\begin{itemize}
    \item We present JiT-World, an agentic world model that grows the world wherever the user goes, unifying just-in-time world construction, persistent user and NPC interaction, and out-of-sight dynamics in a single continuously explorable world.
    \item We propose a 2D box interface that makes just-in-time construction fast. Agents specify object-level spatial intent through 3D boxes, which reduce token cost and construction time compared with coarse meshes, and the video model learns from 2D boxes tracked in in-the-wild videos without paired 3D annotations.
    \item Experiments show that JiT-World follows box conditions more closely than existing video-generation baselines with the highest visual-quality rating, uses fewer output tokens and prepares new regions and interactions faster than coarse meshes, and reflects out-of-view changes when users return.
\end{itemize}

\section{Related Work}
\label{sec:related_work}

\subsection{Agents for World Construction and Behavior}
Building on the spatial reasoning and tool use of recent MLLMs~\cite{qwen25vl2025,qwen3vl2025,internvl352025}, LLM agents can build virtual worlds and control their characters. Agents arrange 3D assets into embodied environments~\cite{holodeck2024}, write Blender code refined through visual feedback~\cite{scenecraft2024}, and assemble simulation-ready scenes~\cite{scenesmith2026}. For behavior, generative agents plan daily activities from memory and reflection~\cite{generativeagents2023}, and Voyager writes executable skills from environment feedback~\cite{voyager2024}. Because a graphics engine renders the result, agents must model every visible surface and motion. JiT-World keeps agents responsible for construction and behavior but asks them only for 3D boxes with text descriptions, leaving detailed appearance and motion to the video model.

\subsection{Video World Models}
Advances in video diffusion models~\cite{svd2023,cogvideox2025,hunyuanvideo2024,wan2025} have enabled broad applications~\cite{animatediff2024,cameractrl2025,sv3d2024,moviedreamer2025}, including video world models that generate the observations of interactive environments. Interactive models learn action-conditioned generation from gameplay videos~\cite{genie2024,gamengen2025,oasis2024} and now run as real-time causal streams with camera control~\cite{minwm2026,solarwm2026,wonder2026}. For long-horizon consistency, they retrieve past frames by camera pose or keep them in memory~\cite{contextasmemory2025,worldmem2025,worldplay2025,matrixgame2026}. Such memory recalls only what the camera has seen, so an object moved out of view leaves no observation to recall. Agents in LingBot-World 2.0 choose character actions~\cite{lingbot22026}, and in the concurrent AgiWorld an agent directs the camera journey~\cite{agiworld2026}, but their decisions persist only in generated views. JiT-World keeps pose-based retrieval and adds an explicit world state whose boxes specify where entities are now.

\subsection{Proxy-Conditioned Generation}
GLIGEN and EliGen ground entity descriptions in image regions~\cite{gligen2023,eligen2025}, and LayoutGPT and AutoStory let language models plan these layouts~\cite{layoutgpt2023,autostory2025}. In video, box sequences and trajectories control object motion~\cite{boximator2024,trailblazer2024}, regional prompts guide editing~\cite{videograin2025}, and 3D boxes control street-view synthesis~\cite{magicdrive2024}. These methods take given boxes for one image or clip and keep no world state. Closer to our setting, recent systems keep world state and pass it to a video model through a proxy. MagPie generates game frames from white-box renders of designer-built scenes~\cite{magpie2026}. Code World Model learns coarse primitive and depth proxies from paired gameplay recordings~\cite{codeworldmodel2026}. JiT-World instead extends the world as users explore, lets NPC agents decide their own actions, and learns from 2D boxes tracked in in-the-wild videos. The concurrent Programmable World Model also renders engine-maintained 3D boxes with a video model~\cite{programmableworldmodel2026}, but its controls cover only entities detected in the first frame, leaving the background uncontrolled and the world fixed to that initial scene. JiT-World represents every scene element, including the background, as boxes that agents construct as the user explores, so the world keeps growing.

\section{Method}
\label{sec:method}

\begin{figure*}[t]
    \centering
    \includegraphics[width=\textwidth]{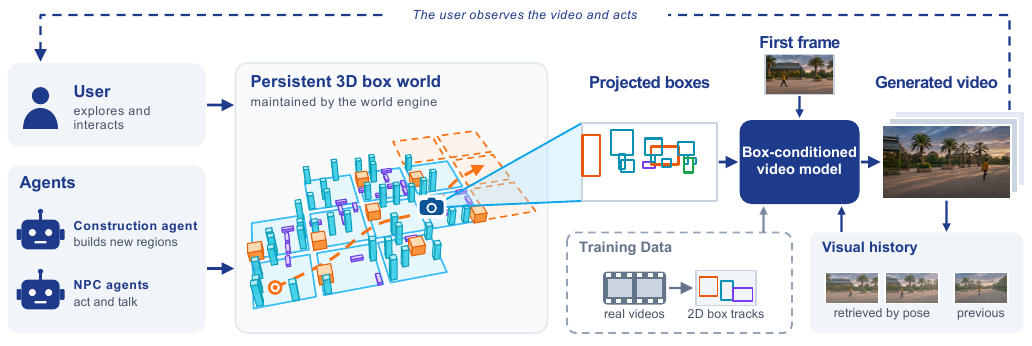}
    \caption{\textbf{Overview of JiT-World.} The construction agent expands unexplored regions, while NPC agents and user actions update a shared 3D box world maintained by the world engine. Projected 2D boxes guide video generation together with visual history comprising the first frame, the previous block, and blocks retrieved by camera pose. Generated video provides feedback for subsequent user actions and updates the visual history. The lower training path extracts 2D box tracks from real videos to supervise box-conditioned generation. Displayed video frames are pre-distillation outputs.}
    \label{fig:overview}
\end{figure*}

Given a world description and user actions, JiT-World generates an explorable world as a stream of video blocks (Figure~\ref{fig:overview}). Sections~\ref{sec:box_interface}--\ref{sec:video_generation} cover the box interface, the framework, world construction, and box-conditioned generation.

\subsection{Boxes as an Interface for World Intent}
\label{sec:box_interface}
JiT-World needs an intermediate representation between agent-driven world construction and video generation. Agents must build and update it quickly during exploration, and the video model must follow it without losing its generative freedom. The representation should therefore separate intended constraints from details left to generation. Coarse geometry blurs this separation. A rough surface or character pose may express a deliberate choice or simply reflect an approximation, yet the video model receives both through the same geometric input. We use boxes to communicate object-level spatial intent, giving agents control over the organization of a world while leaving its detailed visual realization to the video model.

Each entity has a persistent identity, a semantic description, and a 3D bounding box. The box specifies the object's position and spatial extent while leaving its detailed geometry unspecified. Shape, texture, articulated pose, and secondary motion remain open to generation, guided by the supplied text and visual history. In a scene described as carrying an object, for example, character and object boxes specify their relative positions and motion. The description supplies the carrying semantics, while the video model generates the detailed actions. This division expresses an action at object granularity while retaining freedom in its visual execution.

Boxes connect world construction to accessible video supervision. Agents create and modify object layouts by specifying object categories, box sizes, and positions. The world engine can move these entities, execute interactions, and preserve their identities outside the current view. For generation, 3D boxes project into 2D boxes under the user's camera. Corresponding 2D box--video pairs can be obtained directly through detection and tracking. Thus, the learned interface requires neither reconstructed training scenes nor paired 3D annotations.

\subsection{Box-Centric Framework}
\label{sec:method_overview}
JiT-World separates world execution from visual generation through a shared box interface. Starting from a world description, the construction agent plans unexplored regions and NPC agents generate executable behavior. A shared world engine turns their decisions into persistent entities, trajectories, and interaction outcomes. The video model generates observations from projected boxes, text, and visual history. World state stores object states, while visual history stores their generated appearance. The engine can therefore update an object outside the current view. When the object becomes visible again, its current box provides the spatial condition and visual history can supply an appearance reference.

We use \emph{block} for a generated video segment and \emph{chunk} for a spatial unit of world construction. For each user input, the world engine executes user actions and ongoing NPC programs over the next block, adds newly constructed chunks, updates object states and camera poses, and projects box trajectories $\mathcal{B}_k$. The video model then generates block $X_k$ conditioned on these boxes, scene text $s$, entity descriptions $\mathcal{D}_k$, and visual history $\mathcal{H}_k$,
\begin{equation}
    X_k\sim p_\theta(X_k\mid\mathcal{B}_k,s,\mathcal{D}_k,\mathcal{H}_k).
    \label{eq:world_interface}
\end{equation}
Here, $\mathcal{H}_k$ contains the first frame, the preceding generated block, and two earlier generated blocks retrieved by camera pose.

\subsection{Agentic World Construction and Interaction}
\label{sec:world_construction}
\paragraph{Extending a coherent world.}
Just-in-time construction requires new content to fit the world already constructed. We represent the world at block boundary $k$ as an identity-indexed state $\mathcal{S}_k=\{i\mapsto e_i^k\}_{i\in\mathcal{V}_k}$, where $e_i^k=(d_i,\mathbf{b}_i^k,\eta_i^k)$ contains an entity's description, 3D box, and interaction state, including motion and object relations. Construction adds entities to this state, while interaction updates existing entities.

The construction agent separates regional spatial intent from local placement. Given the world description and neighboring context, it produces a regional plan $\mathcal{P}_r=(\mathcal{A}_r,\mathcal{L}_r)$, where $\mathcal{A}_r$ specifies object descriptions and box templates, and $\mathcal{L}_r$ specifies their spatial organization, including building interiors and activity sites. Local choices of content, density, and layout instantiate this plan in requested chunks. The world engine adjusts placements to satisfy support, collision, and passage constraints and returns infeasible interior layouts for revision. Accepted entities acquire persistent identities and extend $\mathcal{S}_k$. Chunks in a region reuse its cached plan, which keeps the region consistent across construction requests.

\paragraph{Constructing regions as users explore.}
\label{sec:runtime}
As users move, we build unexplored areas around them and ahead in their direction of travel, prioritizing the nearest unbuilt chunks. Planning and construction run asynchronously while users explore completed regions, so new regions can be ready before users arrive (Figure~\ref{fig:box_vs_mesh}(a)). We limit the viewing range and build new regions outside it to keep construction out of sight. Entities in chunks completed during block $k$ enter $\mathcal{S}_{k+1}$ and can be projected from the next block onward. When users revisit a region, the world engine loads its saved state instead of constructing it again.

\paragraph{Making interactions persist.}
\label{sec:persistent_interaction}
Interactions must change the world state, not only the generated frames, so that their consequences persist off screen. Each NPC uses an LLM to decide what to do and writes programs that compose navigation, manipulation, and communication from the world engine's supported actions. It reads a structured state of the loaded world around itself, listing nearby objects with their identities, categories, positions, sizes, and supported operations, as well as the user's position, reachable points, and room outlines. Its character profile, dialogue, and execution feedback complete the input, and running programs can query the state again. These queries ignore the user's camera and occlusion, so NPCs can act on objects outside the current view. For example, when asked to place the yellow stool left of the workbench, an NPC writes a carrying program that names the stool and its target location. The world engine checks the path and placement, executes the transport, and saves the stool's new location after release. The video model receives this change only through the projected boxes, because scene and entity text remain fixed across blocks.

\subsection{Box-Conditioned Streaming Generation}
\label{sec:video_generation}
\paragraph{Projecting the box world into video conditions.}
Projected boxes should match the training boxes, which tightly enclose tracked visible masks. For entity $i$ at frame $t$, the engine therefore projects its 3D box under camera pose $(p_t,R_t)$ and removes the parts hidden behind other boxes. Its 2D box $\beta_{i,t}$ is the smallest axis-aligned rectangle enclosing the remaining visible pixels, with coordinates normalized by image size. Fully hidden entities are omitted. The box trajectories $\mathcal{B}_k$ collect the pairs $(i,\beta_{i,t})$ of all visible entities over the frames of block $k$. Persistent identities associate projected boxes with entity descriptions $\mathcal{D}_k=\{(i,d_i)\}$. We encode the trajectories as a box-outline video, preserving the spatial layout while leaving appearance to generation. The outline video is VAE-encoded and concatenated as in-context tokens with the video tokens.

\paragraph{Binding descriptions to moving entities.}
Box trajectories specify where entities appear, but their geometry alone does not specify what those entities are or how they should look. To give box conditions semantic control, we bind each entity description $d_i$ to the video region traced by its box through regional attention. The global prompt $s$ provides scene-wide context, while entity descriptions guide the content within their associated regions. Because video latents are temporally compressed, each video token covers a spatial patch over several frames. A token belongs to the region $\Omega_i$ of entity $i$ if its patch overlaps the entity's box in any of these frames. This keeps moving entities inside their regions after compression, and a token covered by several boxes belongs to all of their regions.

Global and regional conditioning are combined in a single joint attention operation. Its video tokens come from the current block $X_k$ and the visual history $\mathcal{H}_k$ in Eq.~\ref{eq:world_interface}, which consists of the first frame, the preceding block $X_{k-1}$, and two retrieved blocks. The global group $\mathcal{G}_0$ contains global-prompt, box-condition, and all video tokens. For entity $i\ge1$, group $\mathcal{G}_i=\mathcal{T}_i\cup\Omega_i$ contains description tokens $\mathcal{T}_i$ and their region. Entity regions contain only tokens of $X_k$, so box trajectories and entity descriptions condition only the current block. History tokens serve only as visual context.

The regional mask $M^{\rm reg}$ lets a query token $u$ attend to a key token $v$ only when the two share a group. It sets $M^{\rm reg}_{uv}=0$ for such pairs and $-\infty$ otherwise, so blocked pairs receive zero attention weight. The streaming temporal mask $M^{\rm temp}$ uses the same values to control visibility across blocks. Tokens of $X_k$ can attend to the text and box-condition tokens of the current block and to all history tokens, while history tokens cannot attend to $X_k$. Attention is then
\begin{equation}
    O=\operatorname{softmax}\!\left(
    \frac{QK^\top}{\sqrt{d_h}}+M^{\rm reg}+M^{\rm temp}
    \right)V,
    \label{eq:masked_region_attention}
\end{equation}
where $Q,K,V$ come from the joint sequence and $d_h$ is the head dimension. Each video token can attend to global context and the descriptions of all entities whose regions contain it, subject to temporal visibility. These permitted keys share one softmax normalization, jointly weighting scene-wide context and entity-specific semantics in the same token update. Entity text has no direct connection to global or other entity text, so the descriptions stay separate. Video tokens, in contrast, receive both global and regional guidance. Unlike inter-region visual separation~\cite{videograin2025}, cross-region video connections remain available for scene context and interactions.

\paragraph{Retrieving visual history from world coordinates.}
Visual history provides appearance references for entities whose current states are stored by the world engine. We index completed video blocks by camera pose to retrieve earlier views~\cite{contextasmemory2025,magpie2026}. The first frame supplies initial appearance, the preceding block supports local continuity, and two retrieved blocks provide context beyond the recent window. The first frame comes from the real video in training and from GPT-Image at inference. Current box conditions and historical video enter the same attention operation, allowing the video model to use earlier appearance together with updated spatial conditions. Figure~\ref{fig:oos_dynamics} shows how NPCs appear in new positions when the camera returns. For the next block, we rank earlier blocks, excluding the preceding one, by how close their camera positions and orientations are to those of the next block. The two closest blocks are supplied in chronological order, each keeping all of its latent tokens.

\section{Experiments}
\label{sec:experiments}
\begin{figure*}[t]
  \centering
  \includegraphics[width=\textwidth]{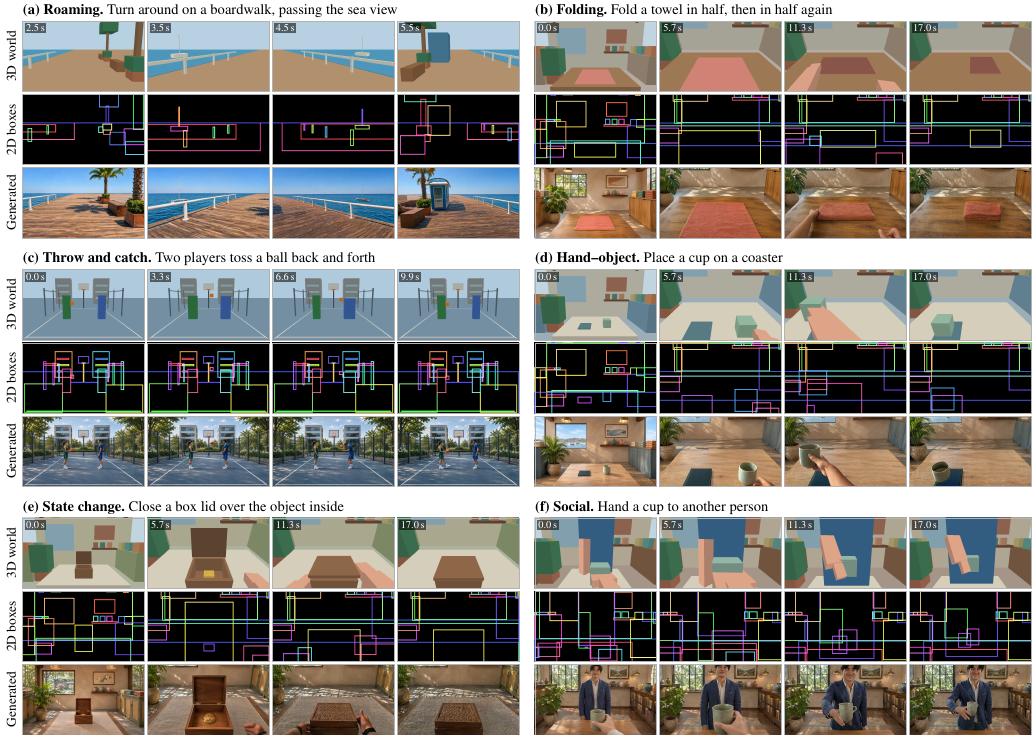}
  \caption{\textbf{Qualitative results across exploration and interaction cases.} Each case shows the 3D box world (top), projected 2D boxes (middle), and generated video (bottom) at four times. The video model generates video in streaming blocks from the first frame, 2D box conditions, text, and generated visual history. It receives no 3D box geometry directly.}
  \label{fig:qualitative}
\end{figure*}

\begin{table*}[htbp]
  \centering
  \footnotesize
  \setlength{\tabcolsep}{2.5pt}
  \definecolor{rendererbest}{HTML}{DCECF9}
  \caption{\textbf{Video model comparison on 30 scenes.} Methods share the initial frame. LingBot-World-Fast and SANA-WM use camera trajectories. Other methods use 2D boxes. Higher is better for all columns. Light blue shading and bold text mark column maxima.}
  \label{tab:renderer_comparison}
  \begin{tabular*}{\textwidth}{@{\extracolsep{\fill}}lcccccccccc@{\hspace{\tabcolsep}}}
    \toprule
    & & \multicolumn{2}{c}{GPT Astra ratings (0--4)} & \multicolumn{7}{c}{VBench-I2V} \\
    \cmidrule(lr){3-4} \cmidrule(l){5-11}
    Method & IoU & \shortstack{Action\\completion} & \shortstack{Visual\\quality} &
    \shortstack{Imaging\\quality} & \shortstack{Aesthetic\\quality} & \shortstack{Subject\\consistency} &
    \shortstack{Background\\consistency} & \shortstack{Motion\\smoothness} & \shortstack{Dynamic\\degree} & \shortstack{Quality\\score} \\
    \midrule
    SolarRenderer~\cite{solarrenderer2026} & 0.422 & 2.93 & 2.47 & 76.02 & 58.80 & 88.56 & 91.12 & 99.22 & 53.33 & \cellcolor{rendererbest}\textbf{78.95} \\
    LynnReal-Omni~\cite{lynnrealomni2026} & 0.501 & 3.60 & 3.33 & \cellcolor{rendererbest}\textbf{77.84} & 55.13 & 88.79 & 90.90 & \cellcolor{rendererbest}\textbf{99.26} & 46.67 & 78.03 \\
    EdenLive~\cite{edenlive2026} & 0.512 & 2.60 & 2.47 & 75.60 & \cellcolor{rendererbest}\textbf{59.63} & 89.08 & \cellcolor{rendererbest}\textbf{91.22} & 99.20 & 33.33 & 77.33 \\
    LingBot-World-Fast~\cite{lingbotworld2026} & 0.140 & 2.47 & 2.27 & 74.76 & 56.98 & 87.89 & 89.65 & 98.48 & 53.33 & 77.43 \\
    SANA-WM~\cite{sanawm2026} & 0.131 & 1.53 & 2.00 & 74.33 & 55.33 & 88.02 & 90.59 & 98.63 & \cellcolor{rendererbest}\textbf{66.67} & 78.61 \\
    \midrule
    JiT-World & \cellcolor{rendererbest}\textbf{0.691} & \cellcolor{rendererbest}\textbf{3.80} & \cellcolor{rendererbest}\textbf{3.53} & 76.19 & 55.71 & \cellcolor{rendererbest}\textbf{90.05} & 90.39 & 99.21 & 40.00 & 77.34 \\
    \bottomrule
  \end{tabular*}
\end{table*}

We evaluate JiT-World as a pipeline that connects agent-driven world construction to streaming video generation. We test whether the video model follows box conditions (Section~\ref{sec:main_results}), whether boxes reduce construction cost compared with coarse meshes (Section~\ref{sec:proxy_evaluation}), and whether world changes persist outside the current view (Section~\ref{sec:memory_evaluation}), followed by ablations (Section~\ref{sec:ablations}).

\subsection{Implementation Details}
\label{sec:training_setup}
\paragraph{Backbone and data.}
We build the video model on MiniMax-H3~\cite{minimaxh32026}. We freeze the pretrained weights and train LoRA adapters with rank 128 and scaling parameter $\alpha=128$ in the attention query, key, value, and output projections and the feed-forward layers. Videos are processed at $832\times480$ resolution. Our training set contains approximately 100,000 clips from Sekai~\cite{sekai2025}, Sekai2~\cite{sekai22026}, and OmniWorld~\cite{omniworld2026}. Qwen3.8 provides scene descriptions and object categories, and SetCon~\cite{setcon2026} tracks the corresponding instances. We convert the tracked masks into tight 2D boxes and pair their trajectories and text descriptions with the original videos. Training consists of three stages.

\paragraph{Stage 1: Box-to-video adaptation.}
We train the adapters with a flow-matching objective to generate RGB video conditioned on the first frame, box-outline video, a global prompt, and entity descriptions. The first frame provides an appearance reference, while regional attention binds each entity description to its box trajectory. This stage uses 124-frame clips and a learning rate of $10^{-4}$ with AdamW. It establishes spatial and semantic control through the box interface before streaming adaptation.

\paragraph{Stage 2: Teacher-forcing adaptation.}
We adapt the box-conditioned model to causal generation in 17-frame blocks~\cite{solarwm2026,anyflow2026}. During training, the target block is conditioned on the first frame, the preceding ground-truth block, and two complete earlier ground-truth blocks sampled from the same recording. The preceding block is dropped with probability $0.5$ to encourage use of nonlocal history. This stage trains the model to generate a new block from observed history. At inference, history consists of previously generated blocks.

\paragraph{Stage 3: Distribution matching distillation.}
We distill the causal model to four denoising steps with DMD~\cite{dmd2024} and timestep shift 3. The student and critic use a learning rate of $10^{-5}$, with five critic updates per student update. We perturb retained history~\cite{helios2026} with Gaussian noise.

\subsection{Main Results}
\label{sec:main_results}
\label{sec:interaction_evaluation}
\paragraph{Qualitative results.}
The results in \Cref{fig:qualitative} demonstrate how JiT-World combines object-level control with detailed visual generation across exploration and interaction. The boxes communicate object positions and motion, while the video model supplies detailed appearance and actions. For example, the towel-folding case represents the changing object extent with boxes, leaving cloth shape and hand motion to generation. These sequences illustrate how the same interface accommodates different interactions without detailed animated assets for each one. Supplementary Sec.~\ref{sec:supp_visualizations} shows more results.

\paragraph{Video model comparison.}
Table~\ref{tab:renderer_comparison} compares JiT-World with five video-generation baselines on 30 scenes. SolarRenderer~\cite{solarrenderer2026}, LynnReal-Omni~\cite{lynnrealomni2026}, and EdenLive~\cite{edenlive2026} receive the same 2D box conditions. LingBot-World-Fast~\cite{lingbotworld2026} and SANA-WM~\cite{sanawm2026} accept camera trajectories, so they serve as references for camera-controlled world models rather than equal-condition baselines. IoU measures overlap between projected target boxes and Grounding DINO detections~\cite{groundingdino2023} on moving tracks, sampled at 2 fps, with missed detections scored zero. We use GPT Astra to rate action completion and visual quality on a 0--4 scale from anonymized frame sequences. We also report six VBench-I2V dimensions and the weighted quality score~\cite{vbenchplus2025}. JiT-World obtains the highest IoU, action-completion rating, and visual-quality rating, with a visual-quality rating of 3.53 compared with 3.33 for the strongest baseline. Its VBench quality score is within 1.61 points of the best baseline.

\subsection{Benefit of Boxes as a Proxy}
\label{sec:proxy_evaluation}
\label{sec:construction_evaluation}
\begin{table}[t]
  \centering
  \footnotesize
  \setlength{\tabcolsep}{4pt}
  \caption{\textbf{Output tokens per 96-object scene.} We average DeepSeek Flash's first responses over 30 paired scenes. Both representations share the same scene brief and layout constraints.}
  \label{tab:proxy_tokens}
  \begin{tabular}{lrr}
    \toprule
    Proxy & Mean output tokens $\downarrow$ & Relative cost $\downarrow$ \\
    \midrule
    3D box & \textbf{981.0} & $1.00\times$ \\
    Three.js coarse mesh & 11,214.3 & $11.43\times$ \\
    \bottomrule
  \end{tabular}
\end{table}

\paragraph{Lower construction cost.}
On 30 paired 96-object scenes, DeepSeek Flash uses $11.43\times$ as many output tokens for Three.js coarse meshes as for boxes (Table~\ref{tab:proxy_tokens}). During exploration, a chunk takes 1.52\,s to construct with boxes and 14.09\,s with coarse meshes on average, and box layouts also score higher in layout plausibility (supplementary Sec.~\ref{sec:supp_proxy_cost}).

\begin{figure*}[t]
    \centering
    \includegraphics[width=\textwidth]{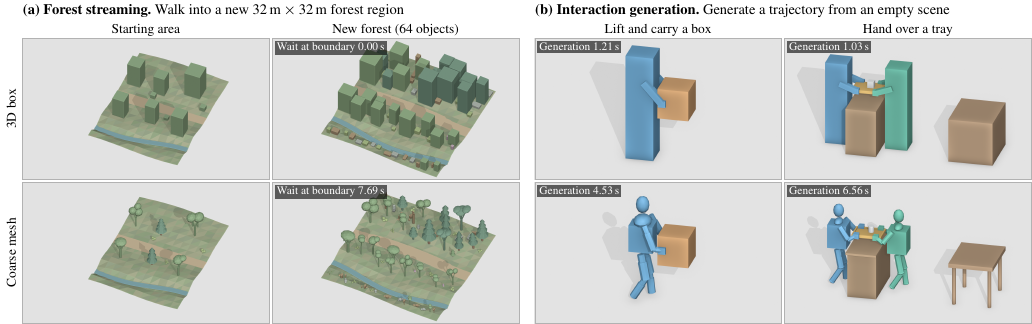}
    \caption{\textbf{Boxes versus coarse meshes as the construction interface.} Both representations are generated by the same LLM with shared object lists, sizes, and constraints. (a) Waiting time at the boundary of a new 64-object forest region, with construction starting 16\,m ahead. (b) Time from the LLM request until the interaction trajectory and required assets are saved and checked.}
    \label{fig:box_vs_mesh}
\end{figure*}

\paragraph{Preparing new regions ahead of the user.}
The engine projects boxes as soon as the layout is ready. In the forest example (\cref{fig:box_vs_mesh}), boxes are ready on arrival and coarse meshes take another 7.69\,s. Fast box construction lets the system prepare new regions ahead of the user.

\paragraph{Faster setup for open-ended interactions.}
For lift-and-carry and tray handover, box setup takes 1.21 and 1.03\,s. Coarse meshes take 4.53 and 6.56\,s (\cref{fig:box_vs_mesh}). The box interface combines planning by coding agents with fine-grained motion generation by the video model.

\begin{table}[t]
  \centering
  \footnotesize
  \setlength{\tabcolsep}{3.5pt}
  \definecolor{boxbest}{HTML}{DCECF9}
  \caption{\textbf{Box-conditioning ablation} using bidirectional models.}
  \label{tab:box_conditioning_ablation}
  \begin{tabular*}{\columnwidth}{@{\extracolsep{\fill}}lcc@{\hspace{\tabcolsep}}}
    \toprule
    Setting & \shortstack{Keyframe\\geometric IoU $\uparrow$} & \shortstack{VBench\\quality score $\uparrow$} \\
    \midrule
    Box video only & 0.874 & \cellcolor{boxbest}\textbf{82.82} \\
    Regional attention only & 0.695 & 82.30 \\
    Both & \cellcolor{boxbest}\textbf{0.960} & 82.67 \\
    \bottomrule
  \end{tabular*}
\end{table}

\begin{figure*}[t]
\centering
\setlength{\tabcolsep}{2pt}
\begin{tabular}{@{}ccc@{\hspace{8pt}}ccc@{}}
\multicolumn{3}{c}{\small\textbf{(a) An NPC steps onto a stone bench}} &
\multicolumn{3}{c}{\small\textbf{(b) An NPC walks to the red stool and stops}}\\
\small Initial view & \small Look away & \small Look back & \small Initial view & \small Look away & \small Look back\\
\includegraphics[width=.145\textwidth]{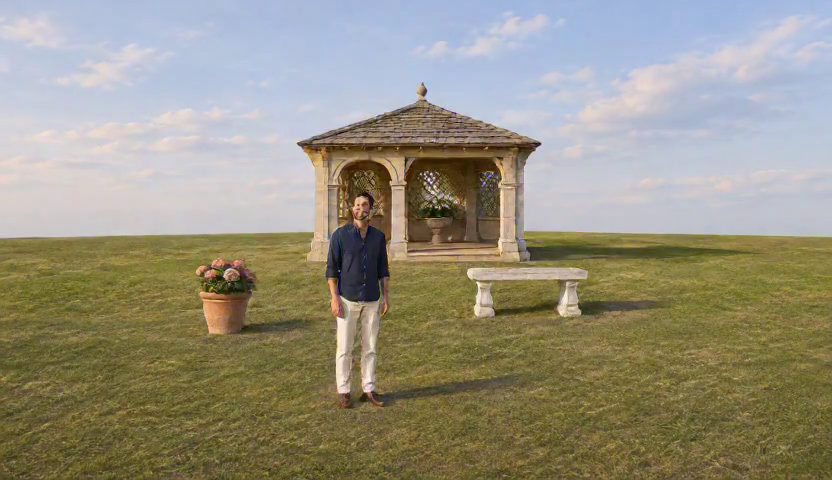} &
\includegraphics[width=.145\textwidth]{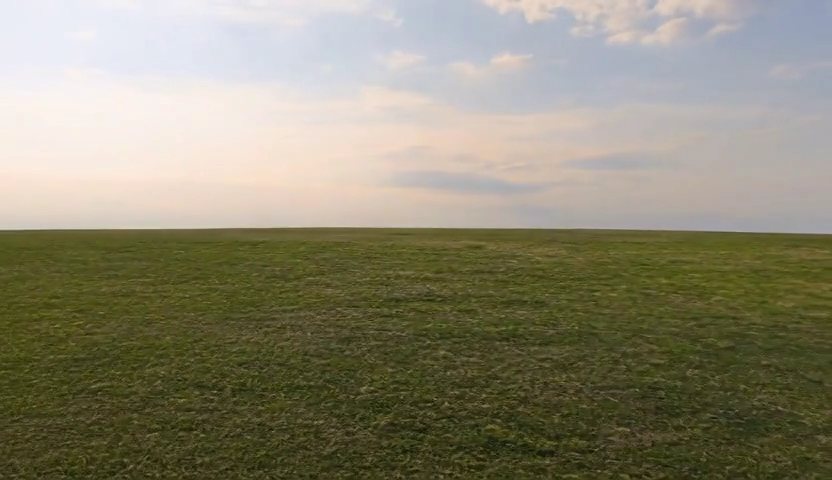} &
\includegraphics[width=.145\textwidth]{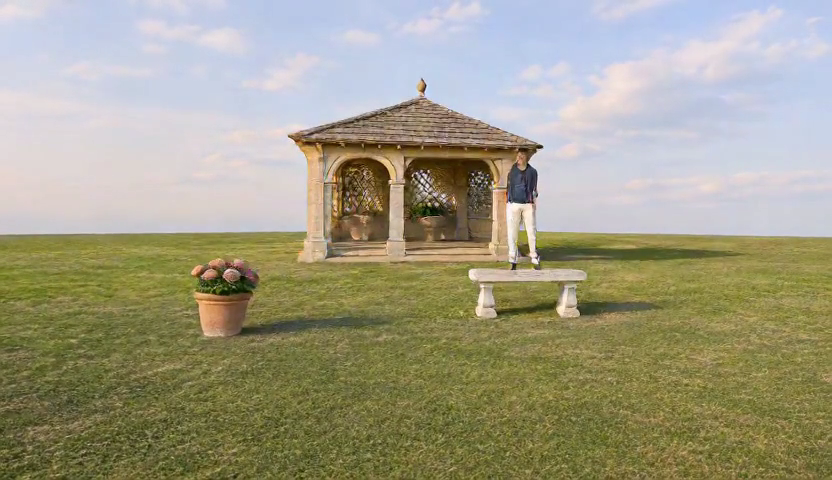} &
\includegraphics[width=.145\textwidth]{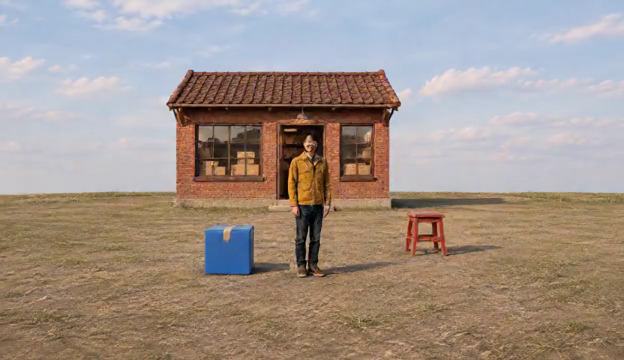} &
\includegraphics[width=.145\textwidth]{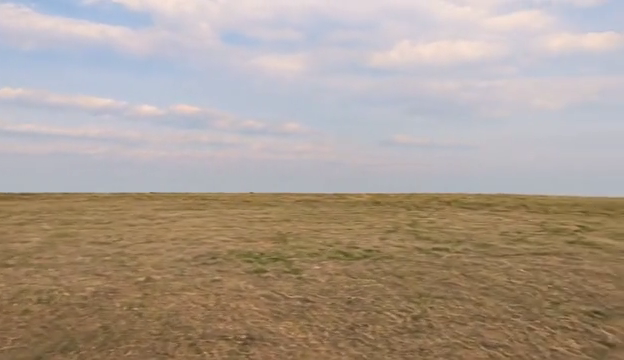} &
\includegraphics[width=.145\textwidth]{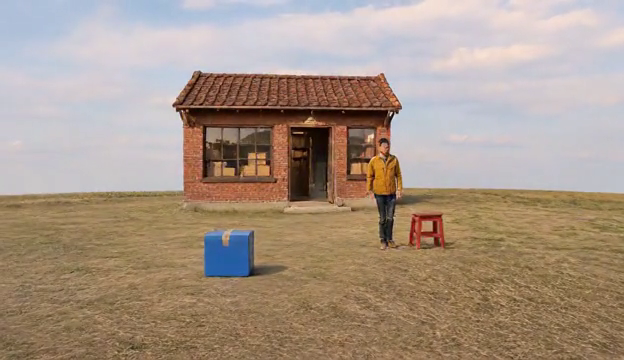}\\[3pt]
\multicolumn{3}{c}{\small\textbf{(c) Duck drifts behind the planting island and reappears}} & \multicolumn{3}{c}{\small\textbf{(d) Pedestrian walks right and out of the original view}}\\
\small Initial view & \small Look away & \small Look back & \small Initial view & \small Look away & \small Look back\\
\includegraphics[width=.145\textwidth]{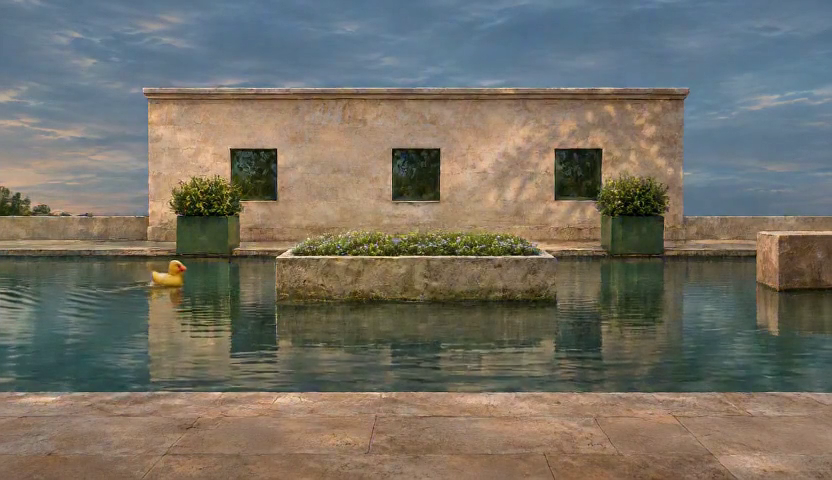} &
\includegraphics[width=.145\textwidth]{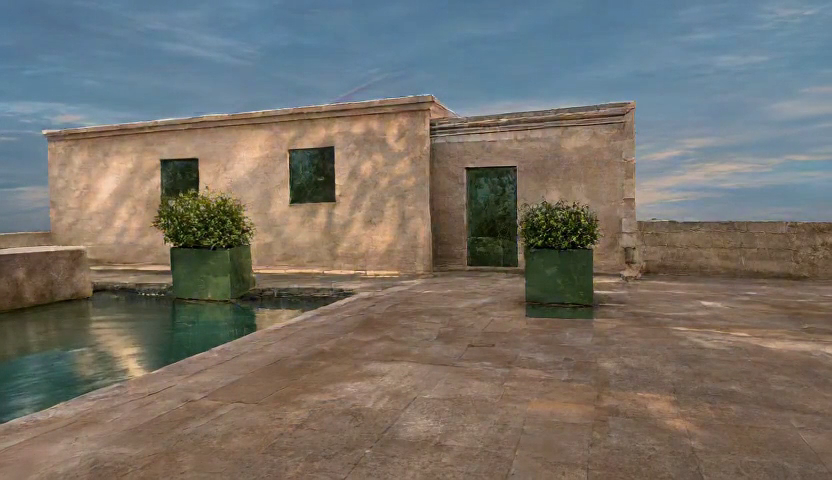} &
\includegraphics[width=.145\textwidth]{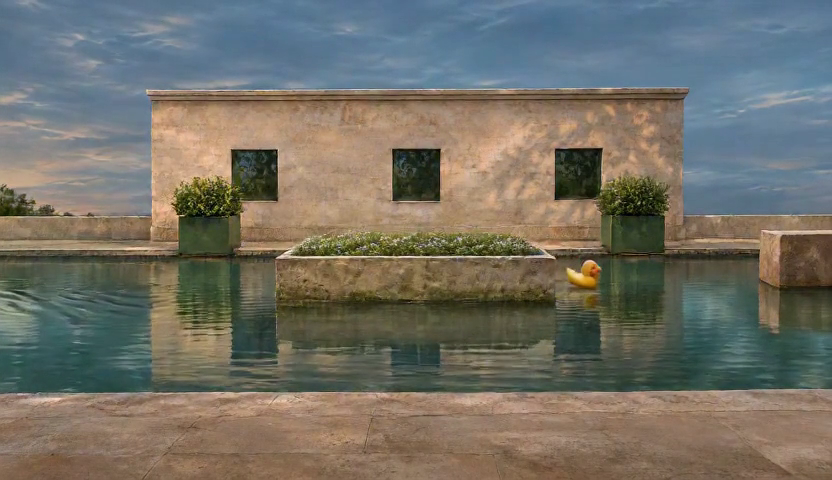} &
\includegraphics[width=.145\textwidth]{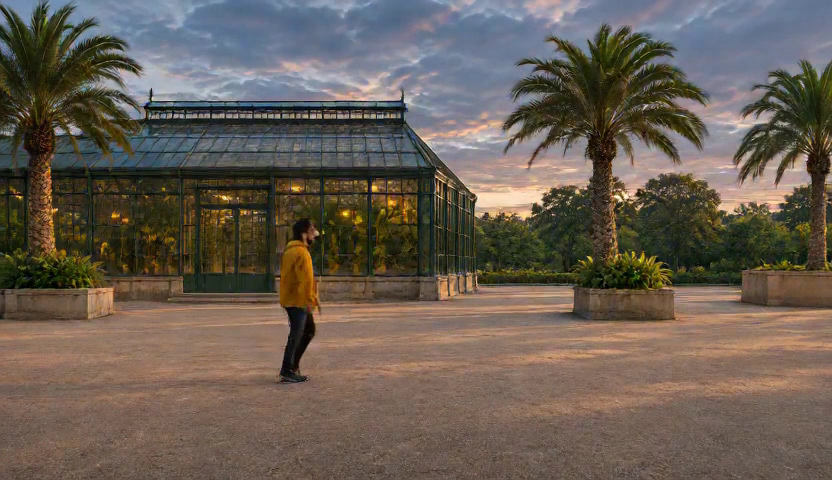} &
\includegraphics[width=.145\textwidth]{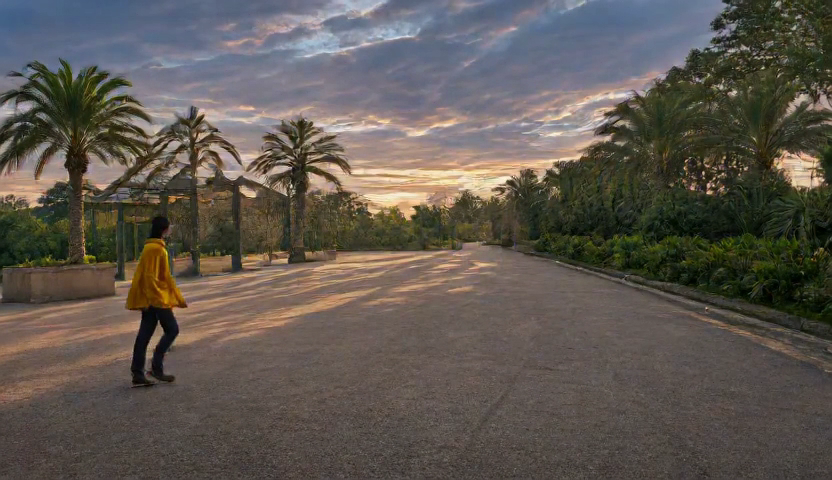} &
\includegraphics[width=.145\textwidth]{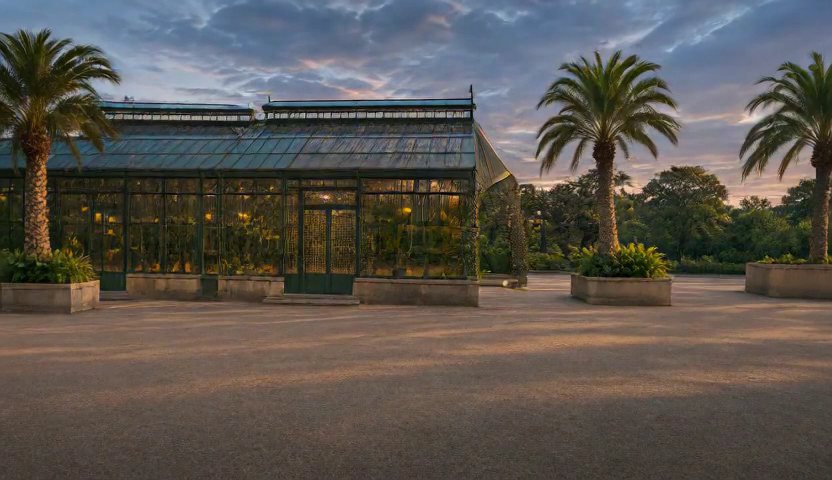}
\end{tabular}
\caption{\textbf{Out-of-sight dynamics.} When the camera returns, an NPC is standing on the stone bench in (a), and another has stopped next to the red stool in (b). The duck in (c) continues behind a planting island and reappears. The pedestrian in (d) walks into the side view and is outside the frame when the camera turns back. Please refer to supplementary material for more visualizations.}
\label{fig:oos_dynamics}
\end{figure*}

\subsection{Out-of-Sight Dynamics}
\label{sec:memory_evaluation}
In \cref{fig:oos_dynamics}, the world engine keeps updating NPCs, a duck, and a pedestrian after they leave the view. When the camera returns, the video model renders their updated positions from the projected boxes. Supplementary Sec.~\ref{sec:supp_npc_actions} varies only the NPC action within the same scene.

\subsection{Ablation Studies}
\label{sec:ablations}
\paragraph{Box conditioning.}
We use bidirectional models for the box-conditioning ablation. Removing regional attention lowers keyframe IoU from 0.960 to 0.874, and removing the box-outline video lowers it to 0.695, while VBench quality changes by at most 0.37 points (\cref{tab:box_conditioning_ablation}). The box-outline video provides most of the spatial control. Regional attention enables finer-grained control by letting text descriptions specify which object appears in each box region and how it looks.

\paragraph{History retrieval.}
We measure visual consistency between the first and second visits to the same camera view under different history settings. Retrieving history by camera pose gives the best scores on all four consistency metrics (\cref{tab:history_retrieval}).

\begin{table}[t]
  \centering
  \footnotesize
  \setlength{\tabcolsep}{3pt}
  \definecolor{historybest}{HTML}{DCECF9}
  \caption{\textbf{History retrieval ablation.} Random and pose-based retrieval add two earlier blocks to the previous block.}
  \label{tab:history_retrieval}
  \begin{tabular*}{\columnwidth}{@{\extracolsep{\fill}}lrrrrr@{}}
    \toprule
    History & IoU $\uparrow$ & DINO $\uparrow$ & LPIPS $\downarrow$ & PSNR $\uparrow$ & SSIM $\uparrow$ \\
    \midrule
    Random history & 0.543 & 0.746 & 0.237 & 17.82 & 0.450 \\
    Previous block only & \cellcolor{historybest}\textbf{0.600} & 0.711 & 0.275 & 16.85 & 0.397 \\
    Pose-based retrieval & 0.592 & \cellcolor{historybest}\textbf{0.825} & \cellcolor{historybest}\textbf{0.154} & \cellcolor{historybest}\textbf{20.10} & \cellcolor{historybest}\textbf{0.504} \\
    \bottomrule
  \end{tabular*}
  \vspace{-12pt}
\end{table}

\section{Conclusion}
We presented JiT-World, an agentic world model that builds new regions as users explore and keeps the world evolving outside the camera view. A box interface connects the world state that agents construct and modify to the video model that generates its visual detail. Agents specify object layouts and behavior in a shared 3D world, and the video model learns to follow 2D boxes from object tracks in real videos. In our experiments, boxes reduce the cost of constructing regions and interactions compared with coarse meshes. The world engine preserves the effects of user and NPC actions in its state, so the video model can show those effects when the camera returns, even if the actions occurred out of sight. JiT-World provides a promising baseline for open-ended world models driven by coding agents. Worlds no longer need to be authored in advance: JiT-World builds them on demand, just in time for wherever the user goes.

\paragraph{Limitations.}
\label{sec:limitations}
Limited resources constrained the scale of our video model training, which contributes to imperfections in appearance and fine-grained motion. Nevertheless, we believe the results still show that the proposed framework can support on-demand construction and persistent interactions within a single world.

{\small\bibliographystyle{ieeenat_fullname}
\bibliography{references}}

\clearpage
\setcounter{figure}{0}
\setcounter{table}{0}
\renewcommand{\theHfigure}{S\arabic{figure}}
\renewcommand{\theHtable}{S\arabic{table}}
\newcommand{\mainref}[1]{\ref{#1}}
\appendix
\renewcommand{\thefigure}{S\arabic{figure}}
\renewcommand{\thetable}{S\arabic{table}}
\definecolor{suppbest}{HTML}{DCECF9}
\newcommand{\best}[1]{\cellcolor{suppbest}\textbf{#1}}
\twocolumn[{%
  {\centering\Large\textbf{\thetitle}\\
  \vspace{0.5em}Supplementary Material\\
  \vspace{1.5em}\par}
}]

\section*{Supplementary Overview}
This supplement examines how JiT-World supports open-ended exploration and persistent interaction. We show how actions taken out of sight affect what the user sees on return, evaluate the cost and spatial quality of world construction, show how coarse mesh proxies mix the intended geometry and placeholder geometry, measure video generation time, and show diverse camera control and filming techniques achieved with 2D boxes alone. Additional visualizations illustrate the framework across a range of scenes and interactions.

\begin{figure*}[t]
  \centering
  \setlength{\tabcolsep}{2pt}
  \small
  \begin{tabular}{@{}ccc@{\hspace{8pt}}ccc@{}}
    Initial view & Look away & Look back & Initial view & Look away & Look back \\[2pt]
    \multicolumn{3}{c}{Move the bench right} & \multicolumn{3}{c}{Carry the blue box left of the stool} \\
    \includegraphics[width=.153\textwidth]{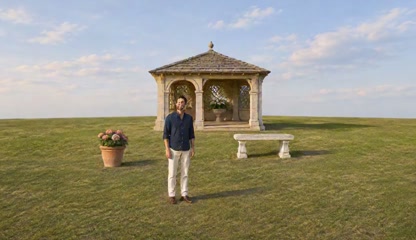} &
    \includegraphics[width=.153\textwidth]{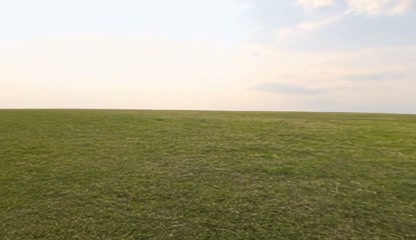} &
    \includegraphics[width=.153\textwidth]{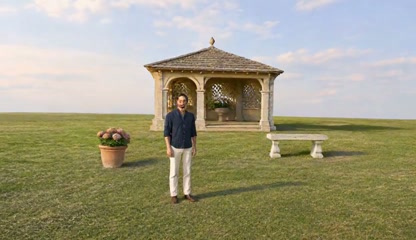} &
    \includegraphics[width=.153\textwidth]{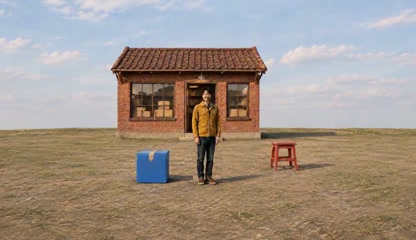} &
    \includegraphics[width=.153\textwidth]{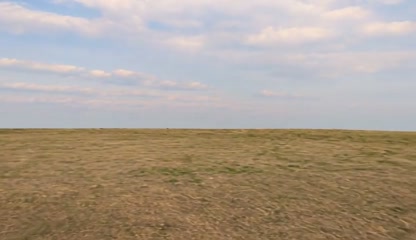} &
    \includegraphics[width=.153\textwidth]{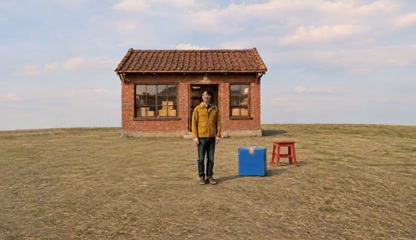} \\[4pt]
    \multicolumn{3}{c}{Walk to the right of the bench} & \multicolumn{3}{c}{Walk to the back of the blue box} \\
    \includegraphics[width=.153\textwidth]{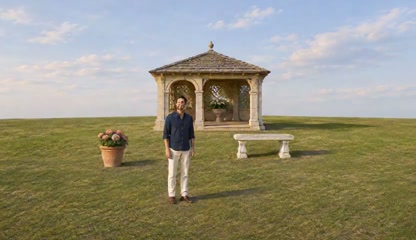} &
    \includegraphics[width=.153\textwidth]{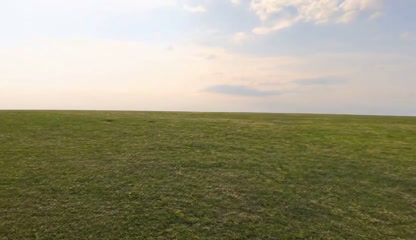} &
    \includegraphics[width=.153\textwidth]{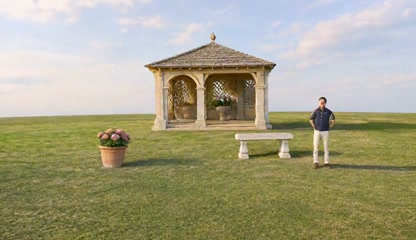} &
    \includegraphics[width=.153\textwidth]{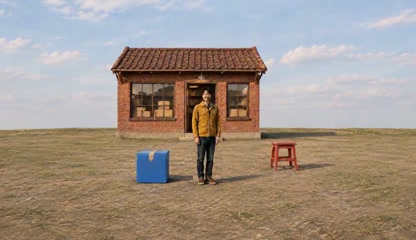} &
    \includegraphics[width=.153\textwidth]{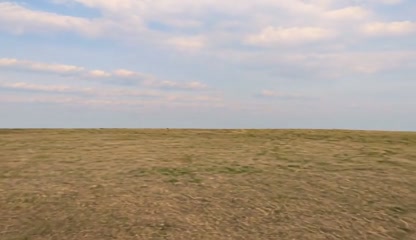} &
    \includegraphics[width=.153\textwidth]{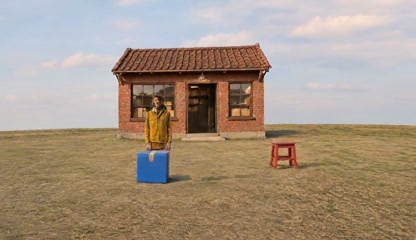} \\[4pt]
    \multicolumn{3}{c}{Raise a hand} & \multicolumn{3}{c}{Bend toward the blue box} \\
    \includegraphics[width=.153\textwidth]{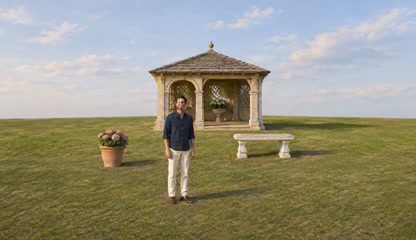} &
    \includegraphics[width=.153\textwidth]{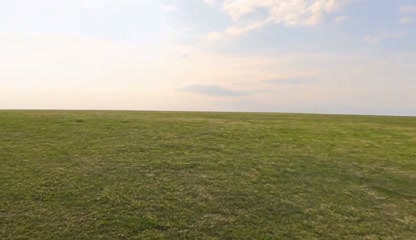} &
    \includegraphics[width=.153\textwidth]{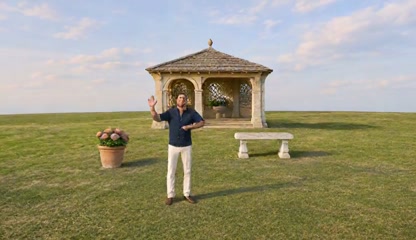} &
    \includegraphics[width=.153\textwidth]{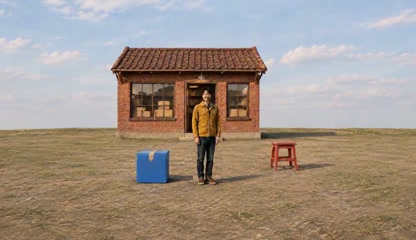} &
    \includegraphics[width=.153\textwidth]{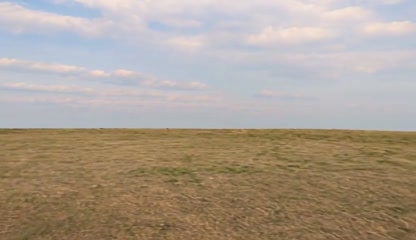} &
    \includegraphics[width=.153\textwidth]{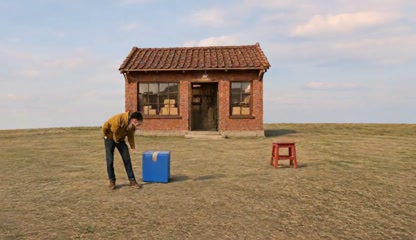} \\
  \end{tabular}
  \caption{\textbf{NPC actions across a camera turn.} Each sequence shows the initial view, the side view while the camera looks away, and the view after the return. Sequences in the same scene share the initial image and camera path and differ only in the action.}
  \label{fig:supp_npc_actions}
\end{figure*}

\section{Different NPC Actions in the Same Scene}
\label{sec:supp_npc_actions}

In JiT-World, the world state determines what happens outside the camera's view, as demonstrated in \Cref{fig:supp_npc_actions}. In each scene, we keep the initial image and camera path fixed and vary only the NPC action, which takes place while the camera looks away. When the camera returns, each sequence shows the outcome of its own action, although no generated frame showed the action and the retrieved history still shows the scene before it. This shows that JiT-World keeps what happens in an explicit, persistent world state rather than in the generated pixels, so events that take place out of view still determine what the user sees.

\section{Incremental World Construction}
\label{sec:supp_proxy_cost}

We use DeepSeek Flash to construct worlds with 3D boxes or coarse meshes. We measure token use over 1,771 chunks across 12 scenes and report construction latency for chunks with at least six objects.

We ran both methods in each scene at 0.7 and 1.4\,m/s. Of the 24 paired runs, five were excluded because the construction agent failed to generate valid layouts within the evaluation time budget. We report mean scores for prompt adherence and layout plausibility across the 19 valid paired runs.

GPT-6.1 Sol assigns each anonymized layout one score per metric on a 0--5 scale. Prompt adherence ranges from missing the core request (0) to meeting all substantive requirements (5). Layout plausibility ranges from unusable (0) to having no evident issues (5), considering support, unintended intersections, object scale, and spatial organization and accessibility.

\begin{figure*}[!tp]
  \centering
  \setlength{\tabcolsep}{2pt}
  \small
  \begin{tabular}{@{}ccc@{}}
    \multicolumn{3}{@{}l@{}}{\textbf{(a) Snow station}} \\[2pt]
    \includegraphics[width=.25\textwidth]{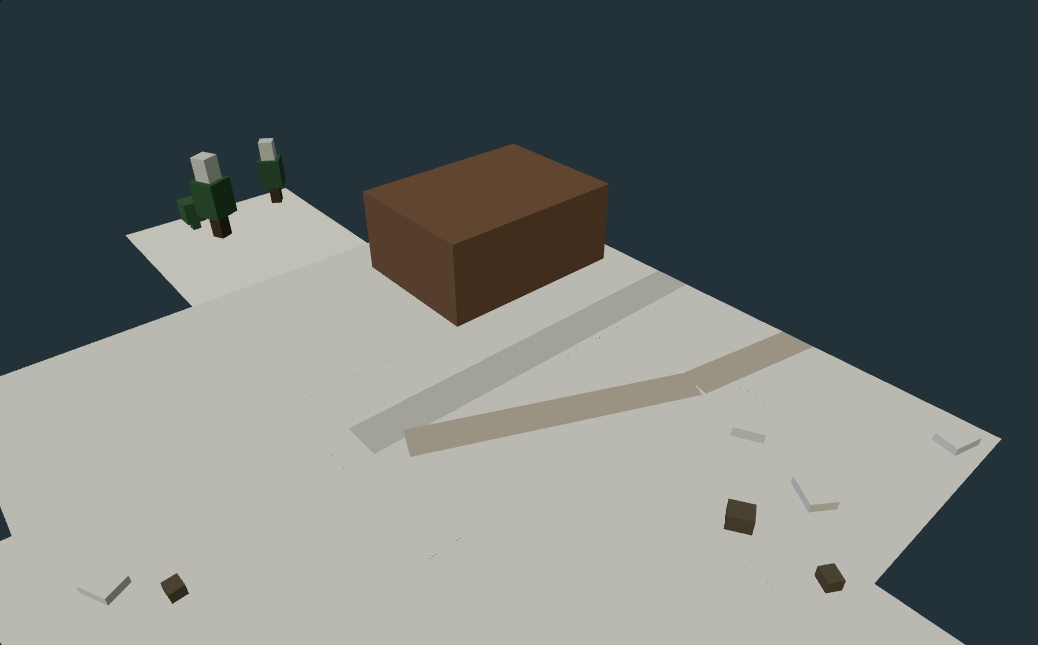} &
    \includegraphics[width=.25\textwidth]{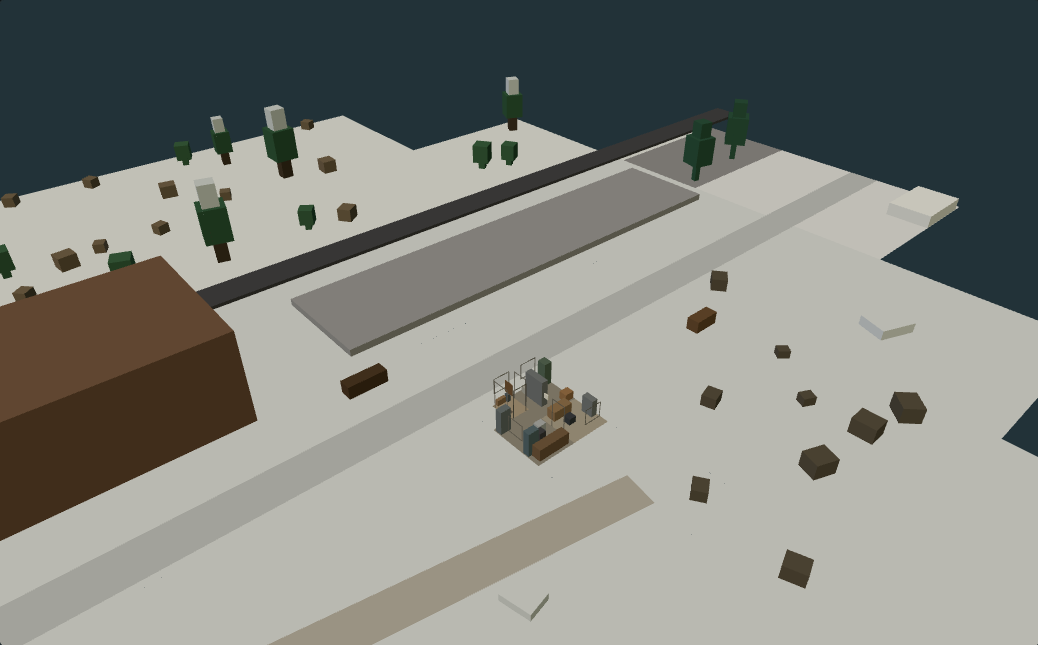} &
    \includegraphics[width=.25\textwidth]{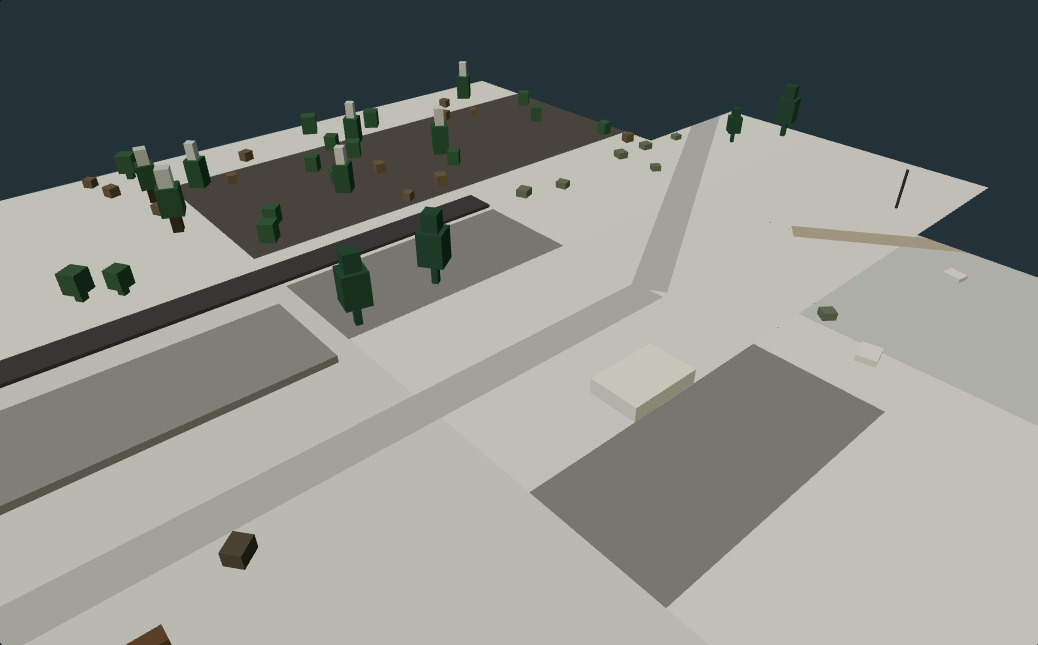} \\
    \includegraphics[width=.25\textwidth]{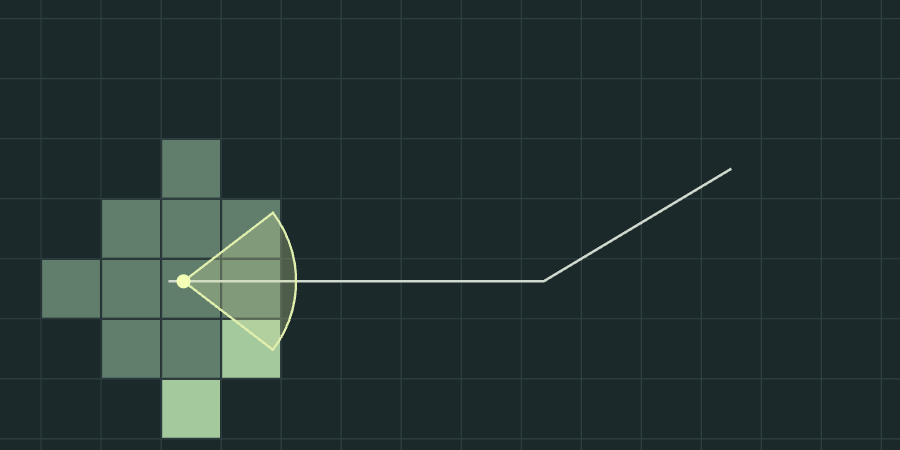} &
    \includegraphics[width=.25\textwidth]{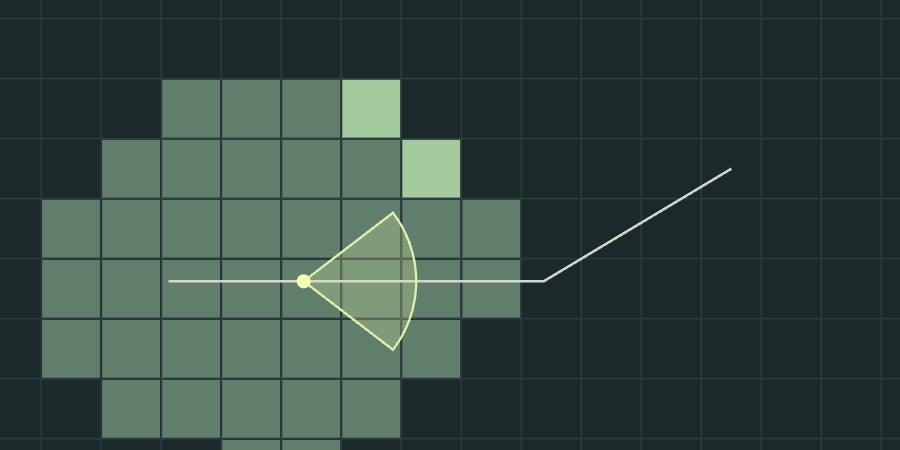} &
    \includegraphics[width=.25\textwidth]{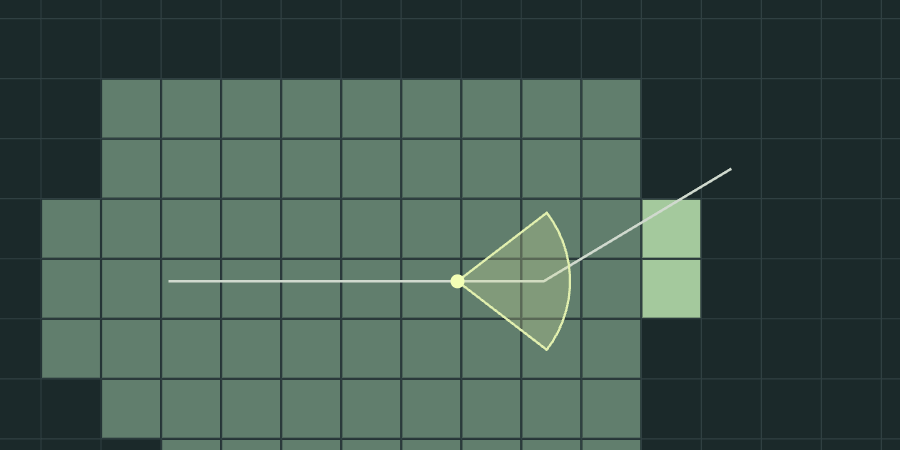} \\
    4\,m $\cdot$ 12 chunks & 36\,m $\cdot$ 40 chunks & 77\,m $\cdot$ 71 chunks \\[5pt]
    \multicolumn{3}{@{}l@{}}{\textbf{(b) Grassland to lake}} \\[2pt]
    \includegraphics[width=.25\textwidth]{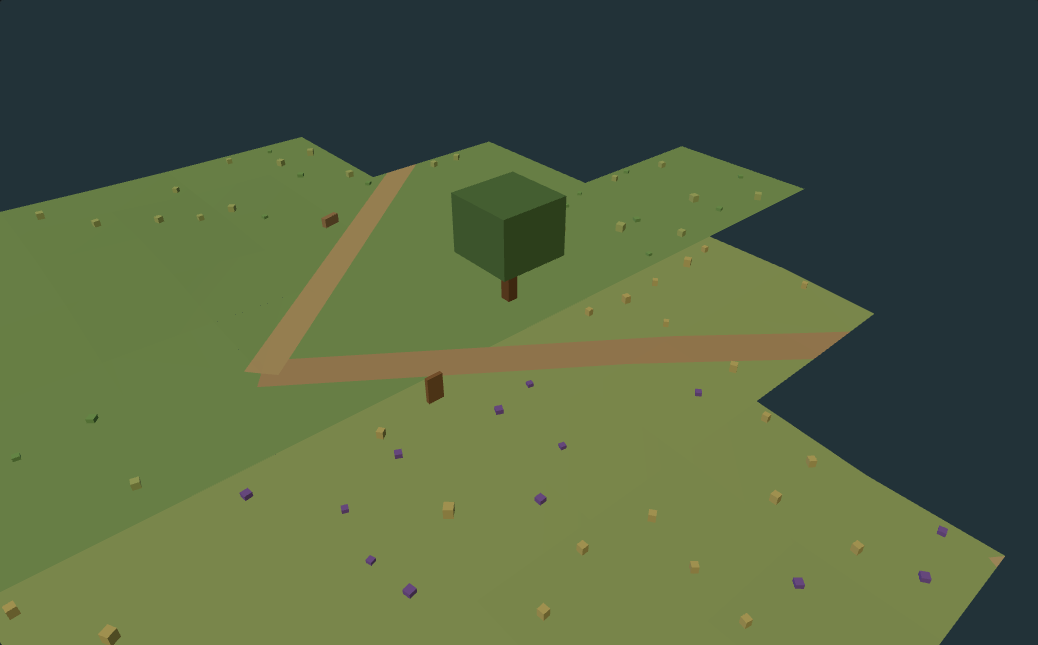} &
    \includegraphics[width=.25\textwidth]{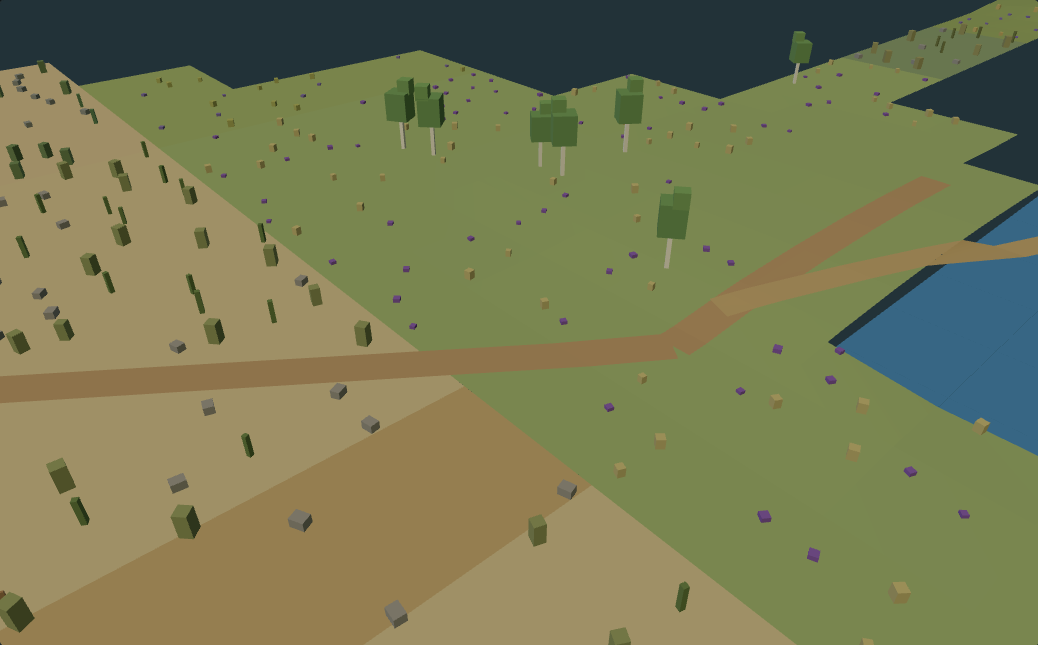} &
    \includegraphics[width=.25\textwidth]{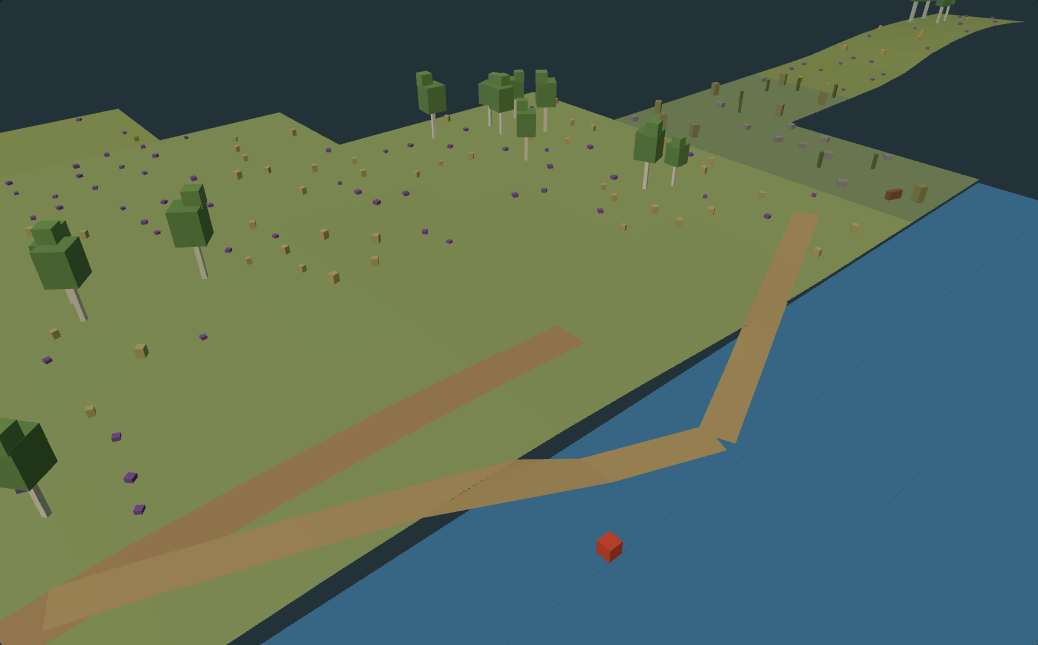} \\
    \includegraphics[width=.25\textwidth]{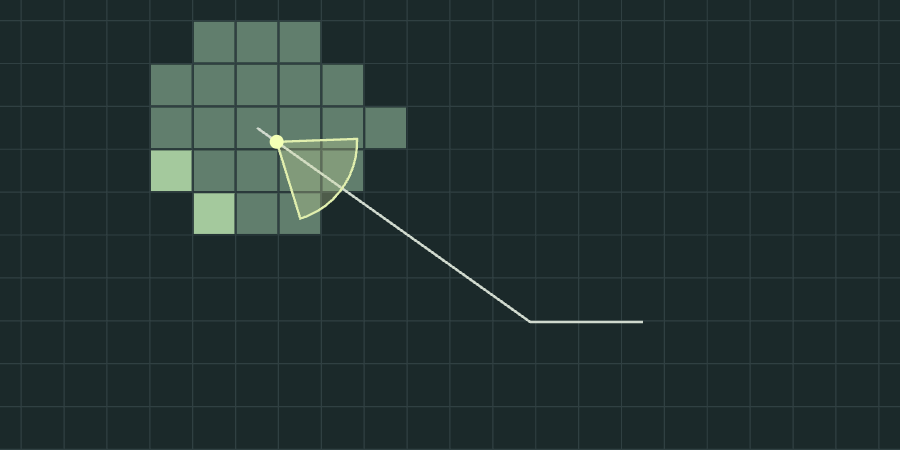} &
    \includegraphics[width=.25\textwidth]{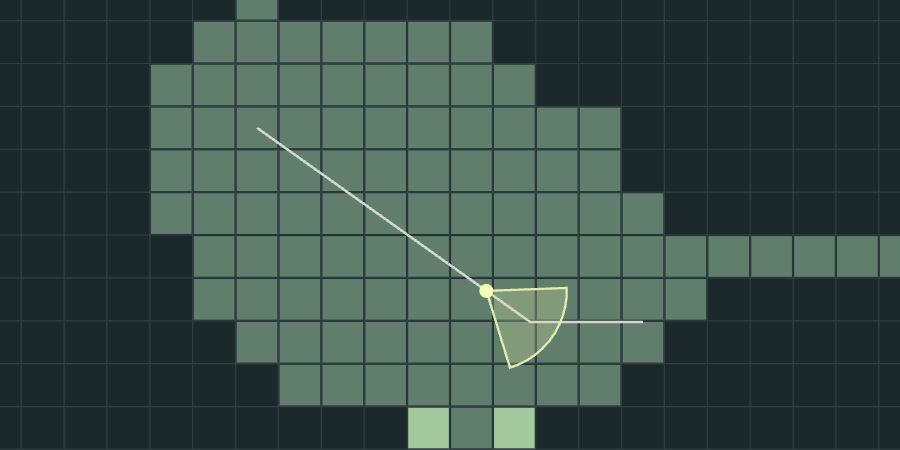} &
    \includegraphics[width=.25\textwidth]{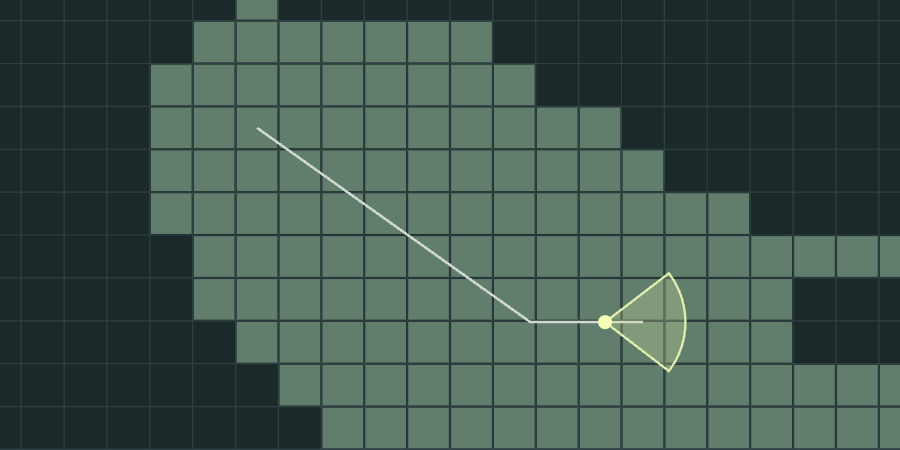} \\
    9\,m $\cdot$ 22 chunks & 105\,m $\cdot$ 103 chunks & 153\,m $\cdot$ 139 chunks
  \end{tabular}
  \caption{\textbf{Box worlds and construction maps during exploration.} Each follow-camera frame is paired with a top-down map at the same walking distance. The pale line shows the route, green tiles show built chunks, and the yellow sector shows the current view. The counts report all chunks built by that point. See the supplementary webpage for a visualization of the construction process.}
  \label{fig:supp_box_construction}
\end{figure*}

Boxes reduce construction latency and token use while preserving layout plausibility. Compared with coarse meshes, boxes cut single-chunk latency from 14.09\,s to 1.52\,s and use 39\% fewer input tokens and 95\% fewer output tokens on the recorded layouts (\cref{tab:supp_construction_cost}). Each box encodes an object's size and pose with a few parameters. This compact description reduces the amount of geometry the agent must generate and avoids mesh assembly errors such as misaligned joints and unintended intersections between parts. Because they avoid these errors, box layouts also score higher on prompt adherence and layout plausibility, while mesh layouts lose points to misassembled parts. \Cref{fig:supp_box_construction} shows how two box worlds expand along the user's route.

\begin{table}[t]
  \centering
  \footnotesize
  \caption{\textbf{World construction from scratch.} Token counts are pooled over 1,771 chunks across 12 scenes. Latency is averaged over chunks with at least six objects. We evaluate prompt adherence and layout plausibility on 19 valid paired runs.}
  \label{tab:supp_construction_cost}
  \begin{tabular}{@{}lrr@{}}
    \toprule
    Metric & 3D boxes & Coarse mesh \\
    \midrule
    Input tokens / chunk $\downarrow$ & \best{563.0} & 917.0 \\
    Output tokens / chunk $\downarrow$ & \best{108.3} & 2{,}235.2 \\
    Mean chunk latency (s) $\downarrow$ & \best{1.52} & 14.09 \\
    Prompt adherence (0--5) $\uparrow$ & \best{4.32} & 4.16 \\
    Layout plausibility (0--5) $\uparrow$ & \best{4.42} & 4.05 \\
    \bottomrule
  \end{tabular}
\end{table}

\section{Ambiguity of Coarse Mesh Proxies}
\label{sec:supp_mesh_ambiguity}

In this section, we present an example of the ambiguity that existing proxy representations such as coarse meshes. A coarse mesh encodes two kinds of content in the same geometry. Some of it is the intended appearance, which the video should follow exactly. The rest is a placeholder that the agent could only approximate, which the video should correct. Nothing in the mesh indicates which is which. A 2D box does not have this ambiguity, since it specifies only position, extent, and motion and leaves everything inside it to the video model.

\begin{figure*}[!tp]
  \centering
  \includegraphics[width=\textwidth]{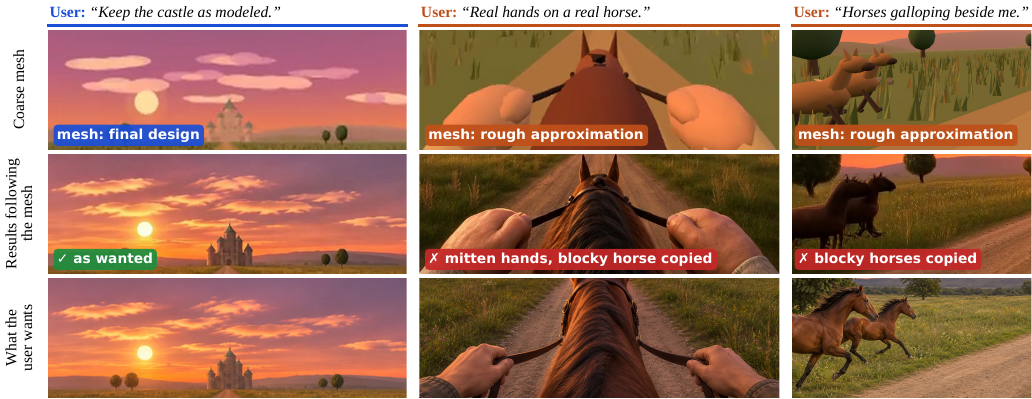}
  \caption{\textbf{The same coarse mesh carries different user intents.} Each column shows one region of the same first-person ride. The mesh is the final design for the castle but only a rough approximation of the hands and the horses. The results following the mesh (middle row) treat all three alike. The bottom row shows the results the user wants, which are generated from box inputs of the same scene.}
  \label{fig:supp_mesh_ambiguity}
\end{figure*}

\Cref{fig:supp_mesh_ambiguity} shows both kinds in one first-person ride. The user wants the castle on the horizon to follow the given geometry, whereas the rider's mitten-shaped hands, the blocky horse being ridden, and the blocky herd only roughly approximate real hands, a real horse, and a galloping herd. A generative model conditioned to follow the mesh treats both alike. It keeps the castle as the user wants, and it also copies the mitten-shaped hands, the wrong head and back of the ridden horse, and the stiff, blocky herd. We use GPT Image to generate both the middle and bottom rows of \cref{fig:supp_mesh_ambiguity}. GPT Image receives the coarse mesh for the middle row and only boxes and their corresponding regional descriptions for the bottom row. The results show that even a top-tier generative model faces this ambiguity when conditioned on a coarse mesh. The boxes and descriptions specify where and what to generate, leaving detailed shapes to the model and avoiding the ambiguity of which proxy geometry to follow and which to correct.

This ambiguity lies in the representation, not in a particular renderer. Mesh--video training pairs teach a model to follow the mesh, but they do not teach it to distinguish geometry that should be kept from geometry that only roughly approximates the intended content. At inference, agents approximate geometry in ways that the training pairs do not cover, so the model has no basis for deciding what to correct. Making meshes precise enough to remove the ambiguity would require agents to model detailed geometry, which is the cost that just-in-time construction avoids. Boxes carry the same meaning in training and at inference: boxes tracked from real videos and boxes written by agents both state only where an entity is and how large it is. The video model therefore never has to infer which part of its input to correct. Boxes also preserve much of the video model's own generative capability, rather than reducing it to a quality enhancer for rendered geometry.

\section{Video Model Inference Time}
\label{sec:supp_backend_timing}

In a distributed deployment across four GPUs, JiT-World's video model generates a 17-frame block in 1.26\,s (\cref{tab:backend_timing}). It renders successive updates from the world engine as the user explores and interacts. This blockwise design provides a foundation for real-time, closed-loop world generation.

\begin{table}[t]
  \centering
  \small
  \caption{\textbf{Generation time per 17-frame block.} Mean time at $832\times480$ with four denoising steps, including denoising and decoding.}
  \label{tab:backend_timing}
  \begin{tabular}{lrrr}
    \toprule
    Method & Denoise (s) & Decode (s) & Total (s) \\
    \midrule
    SolarRenderer & 0.959 & 0.199 & 1.158 \\
    JiT-World & 1.143 & 0.112 & 1.255 \\
    \bottomrule
  \end{tabular}
\end{table}

\section{Camera Control with 2D Boxes}
\label{sec:supp_camera}

\begin{figure*}[!tp]
  \centering
  \setlength{\tabcolsep}{1pt}
  \begin{tabular}{@{}cccc@{}}
    \multicolumn{4}{@{}l@{}}{\small \textbf{(a) Vehicle rig}}\\[2pt]
    \includegraphics[width=.243\textwidth]{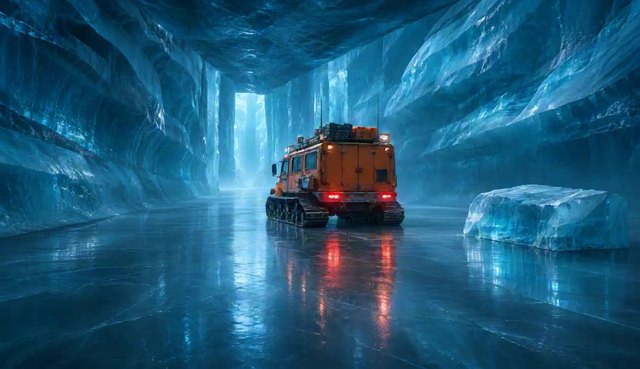} &
    \includegraphics[width=.243\textwidth]{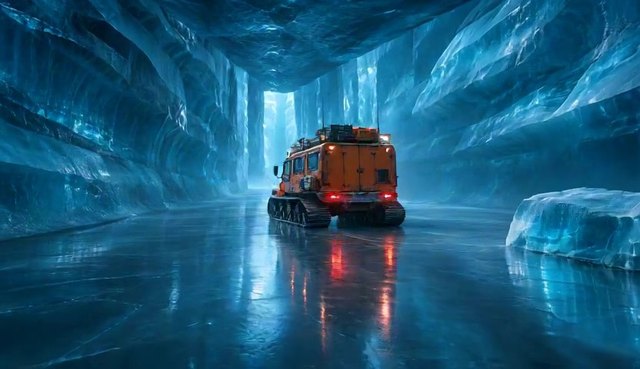} &
    \includegraphics[width=.243\textwidth]{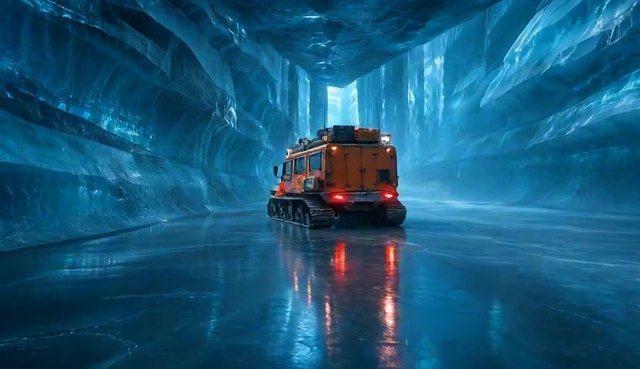} &
    \includegraphics[width=.243\textwidth]{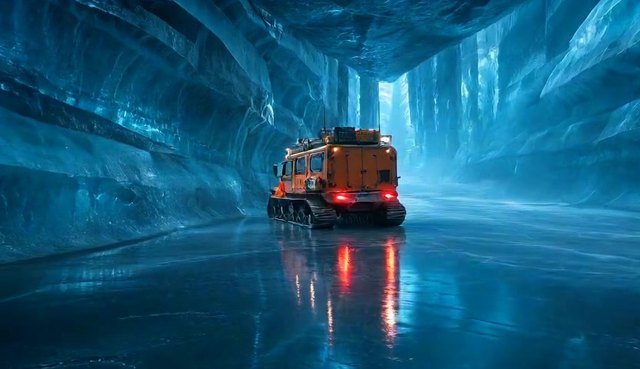}\\[6pt]
    \multicolumn{4}{@{}l@{}}{\small \textbf{(b) Snap zoom}}\\[2pt]
    \includegraphics[width=.243\textwidth]{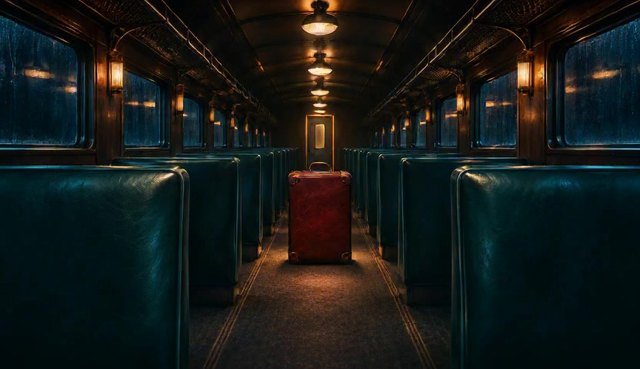} &
    \includegraphics[width=.243\textwidth]{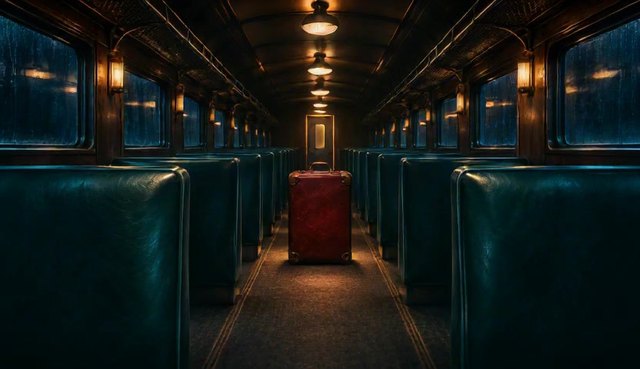} &
    \includegraphics[width=.243\textwidth]{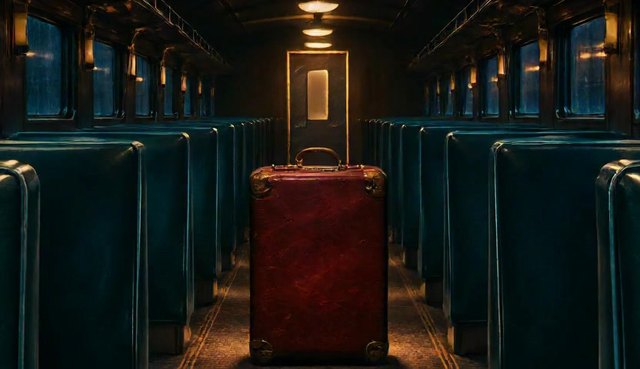} &
    \includegraphics[width=.243\textwidth]{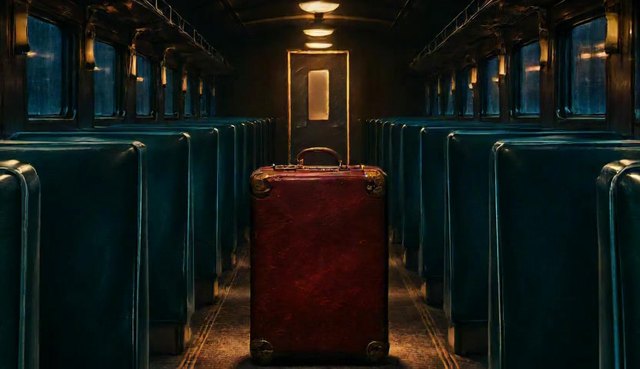}\\[6pt]
    \multicolumn{4}{@{}l@{}}{\small \textbf{(c) Dolly zoom, pulling back}}\\[2pt]
    \includegraphics[width=.243\textwidth]{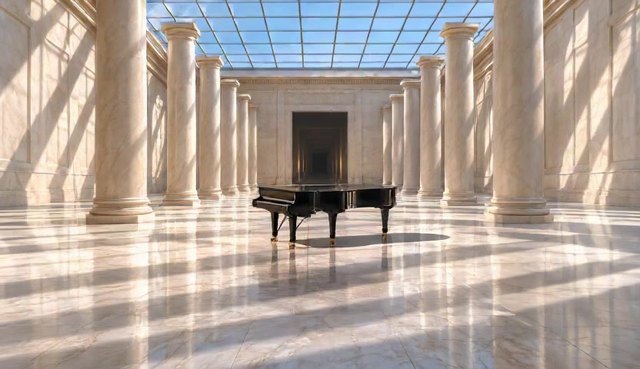} &
    \includegraphics[width=.243\textwidth]{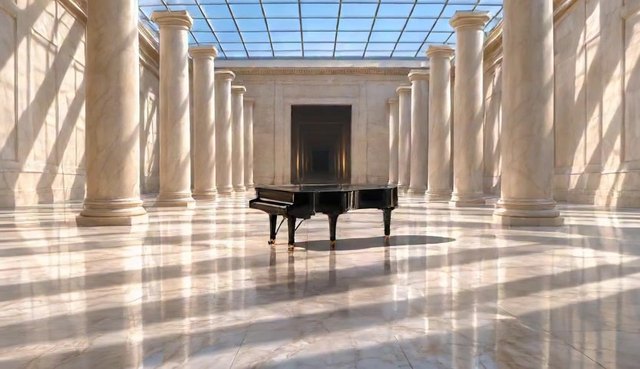} &
    \includegraphics[width=.243\textwidth]{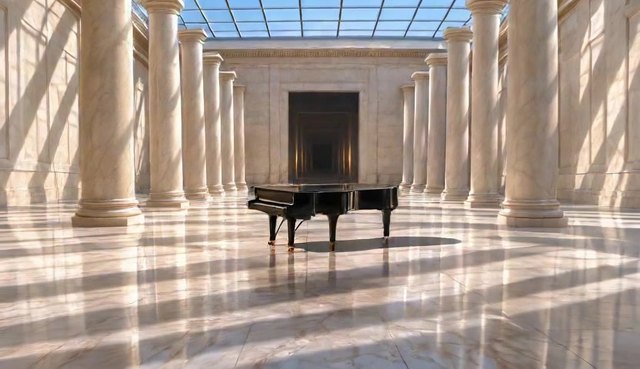} &
    \includegraphics[width=.243\textwidth]{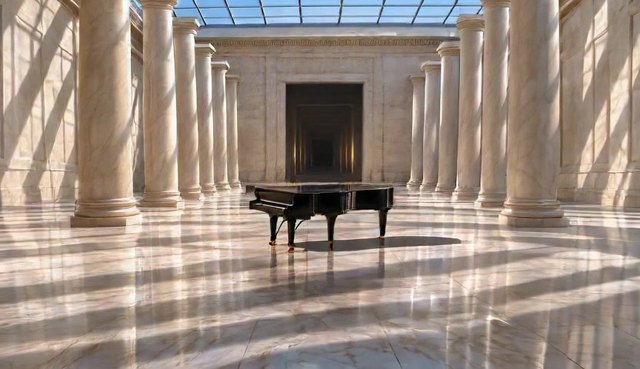}\\[6pt]
    \multicolumn{4}{@{}l@{}}{\small \textbf{(d) Dolly zoom, pushing in}}\\[2pt]
    \includegraphics[width=.243\textwidth]{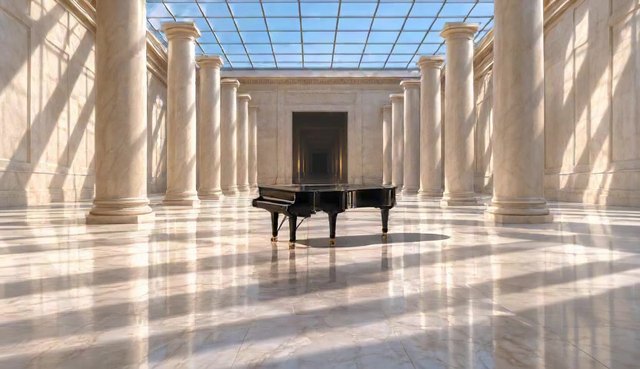} &
    \includegraphics[width=.243\textwidth]{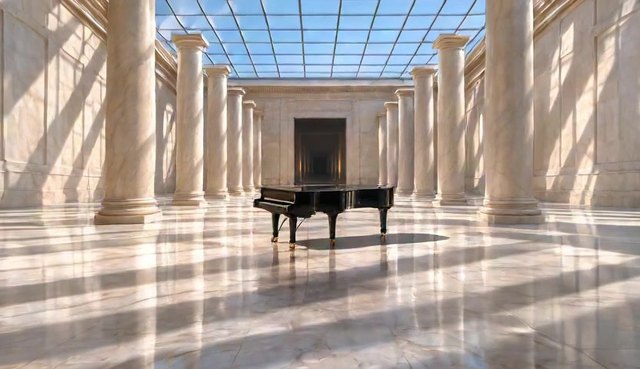} &
    \includegraphics[width=.243\textwidth]{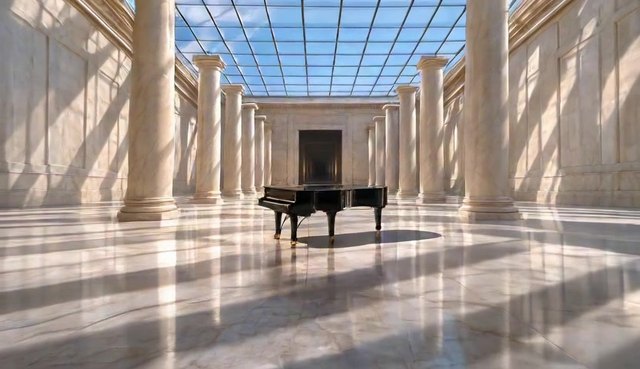} &
    \includegraphics[width=.243\textwidth]{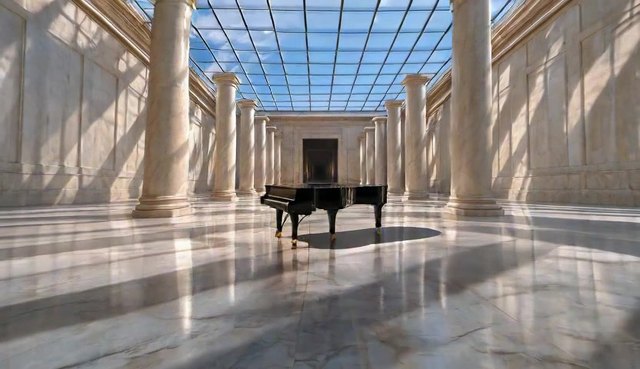}\\[6pt]
    \multicolumn{4}{@{}l@{}}{\small \textbf{(e) Dolly zoom in a temple}}\\[2pt]
    \includegraphics[width=.243\textwidth]{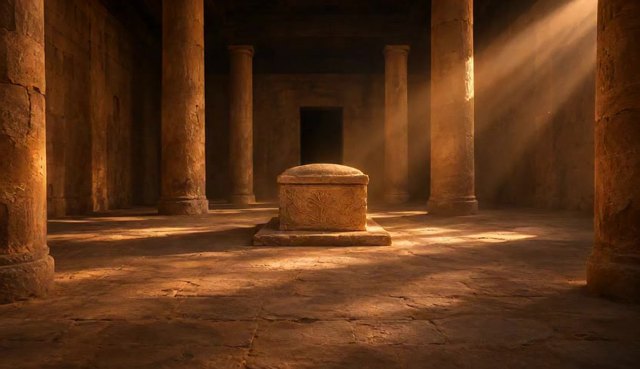} &
    \includegraphics[width=.243\textwidth]{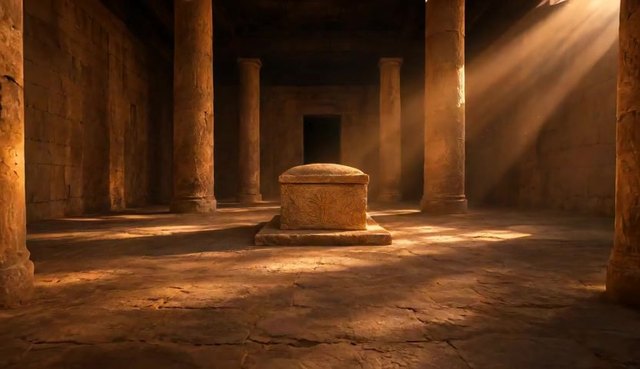} &
    \includegraphics[width=.243\textwidth]{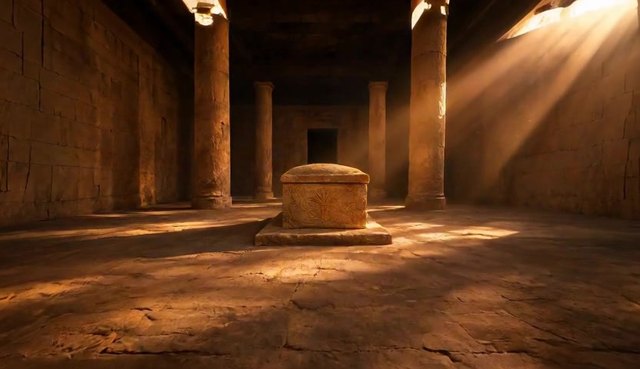} &
    \includegraphics[width=.243\textwidth]{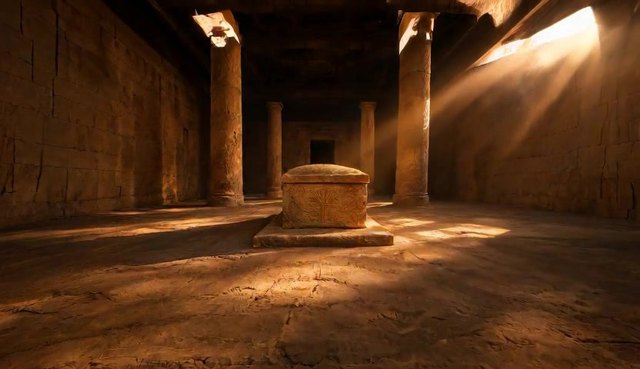}\\[6pt]
  \end{tabular}
  \caption{\textbf{Camera control with 2D boxes: rigs and lenses.} The camera path and field of view are set in the 3D box world, and the video model sees only the projected 2D boxes, the first frame, and the text.}
  \label{fig:supp_camera_lens}
\end{figure*}

\begin{figure*}[!tp]
  \centering
  \setlength{\tabcolsep}{1pt}
  \begin{tabular}{@{}cccc@{}}
    \multicolumn{4}{@{}l@{}}{\small \textbf{(a) Frozen moment}}\\[2pt]
    \includegraphics[width=.243\textwidth]{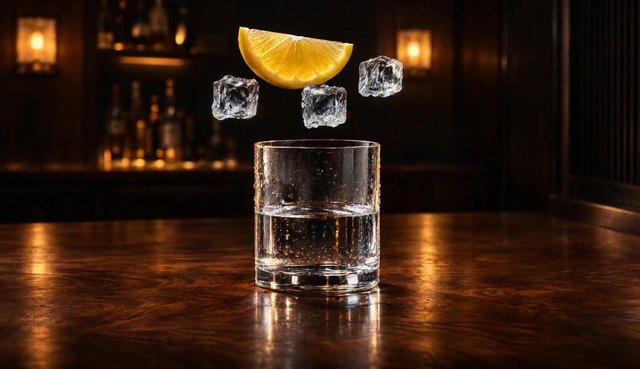} &
    \includegraphics[width=.243\textwidth]{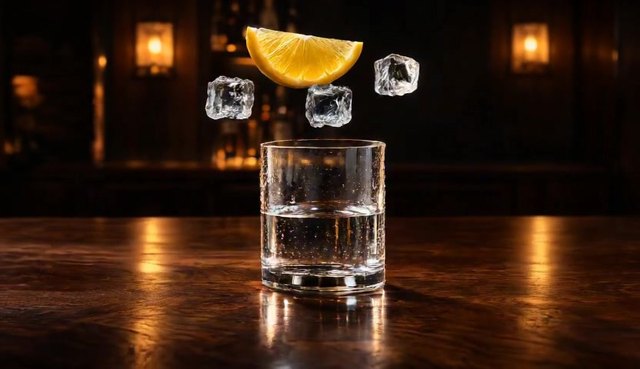} &
    \includegraphics[width=.243\textwidth]{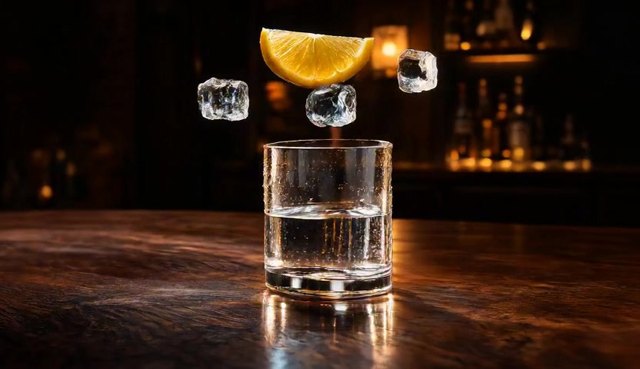} &
    \includegraphics[width=.243\textwidth]{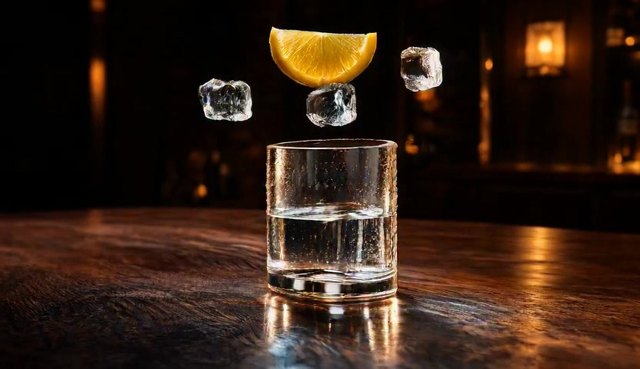}\\[6pt]
    \multicolumn{4}{@{}l@{}}{\small \textbf{(b) Arc shot}}\\[2pt]
    \includegraphics[width=.243\textwidth]{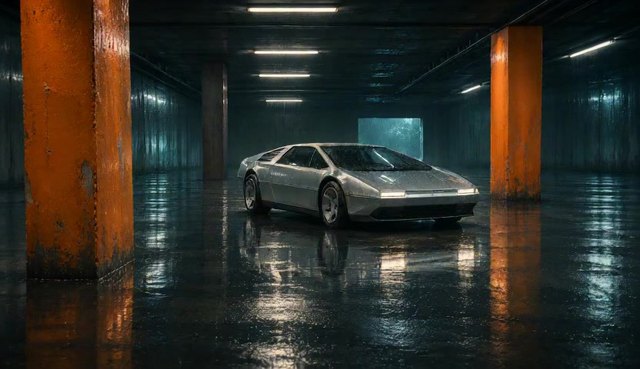} &
    \includegraphics[width=.243\textwidth]{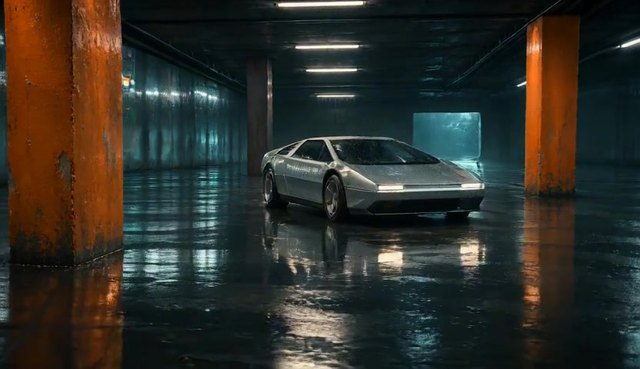} &
    \includegraphics[width=.243\textwidth]{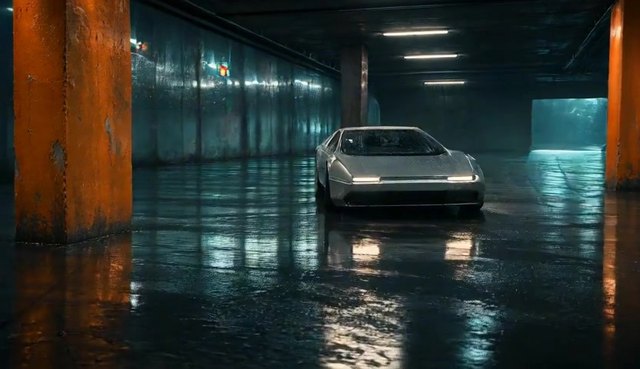} &
    \includegraphics[width=.243\textwidth]{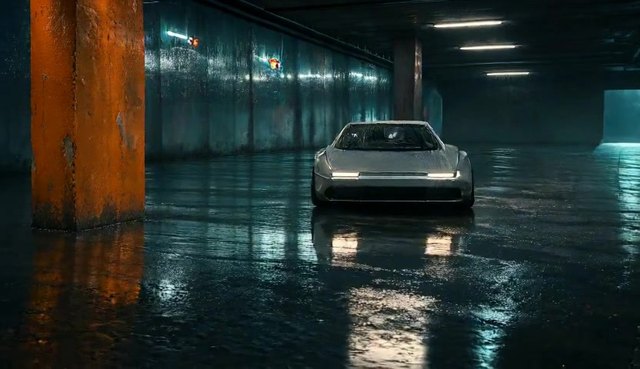}\\[6pt]
    \multicolumn{4}{@{}l@{}}{\small \textbf{(c) Tracking shot}}\\[2pt]
    \includegraphics[width=.243\textwidth]{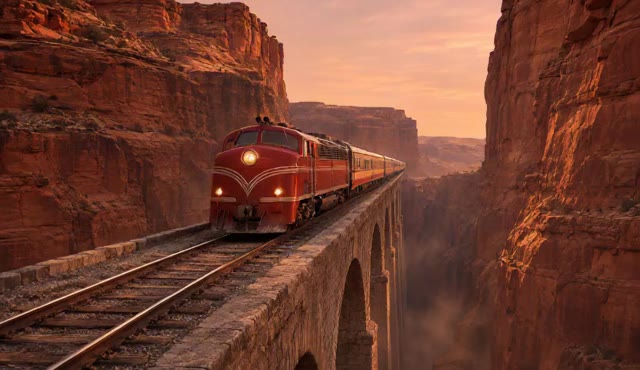} &
    \includegraphics[width=.243\textwidth]{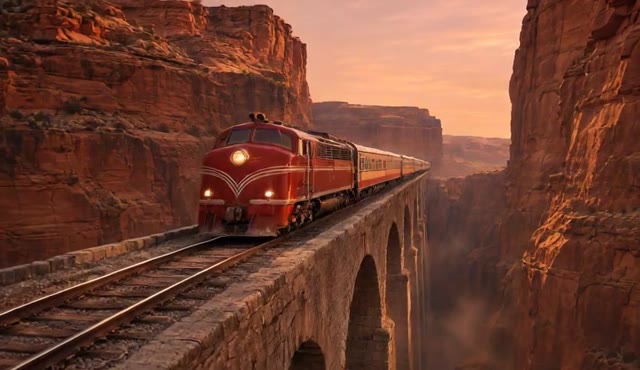} &
    \includegraphics[width=.243\textwidth]{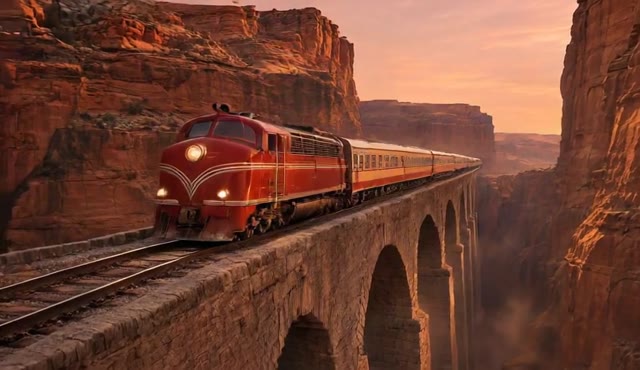} &
    \includegraphics[width=.243\textwidth]{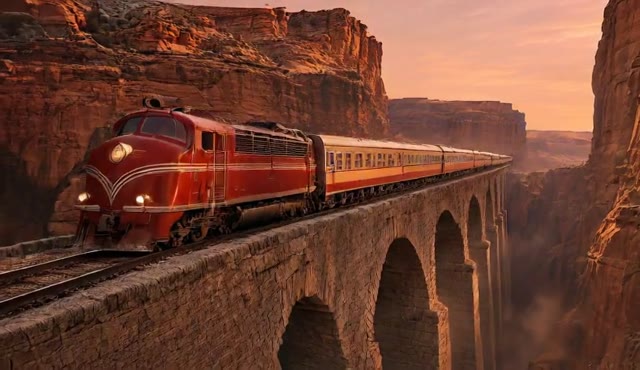}\\[6pt]
    \multicolumn{4}{@{}l@{}}{\small \textbf{(d) Helicopter tracking shot}}\\[2pt]
    \includegraphics[width=.243\textwidth]{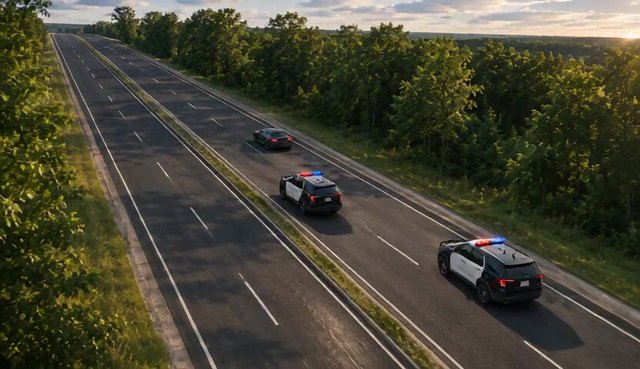} &
    \includegraphics[width=.243\textwidth]{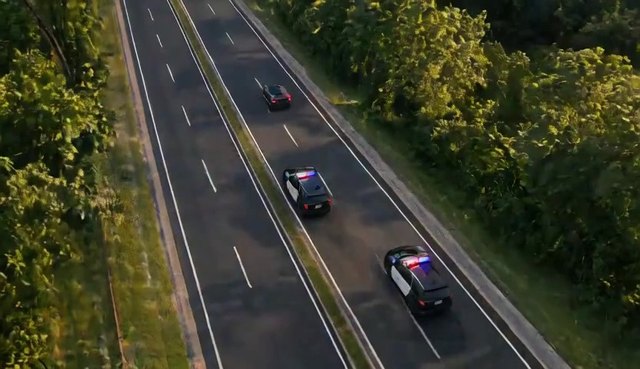} &
    \includegraphics[width=.243\textwidth]{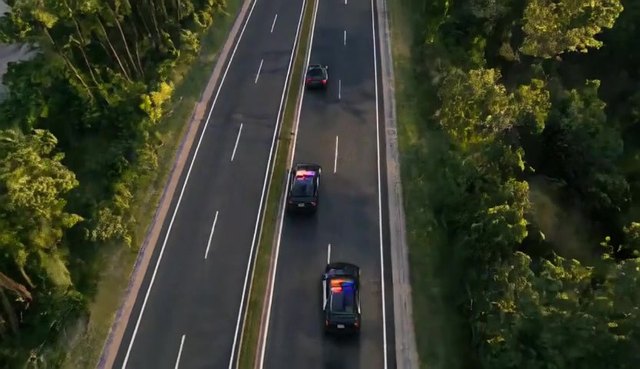} &
    \includegraphics[width=.243\textwidth]{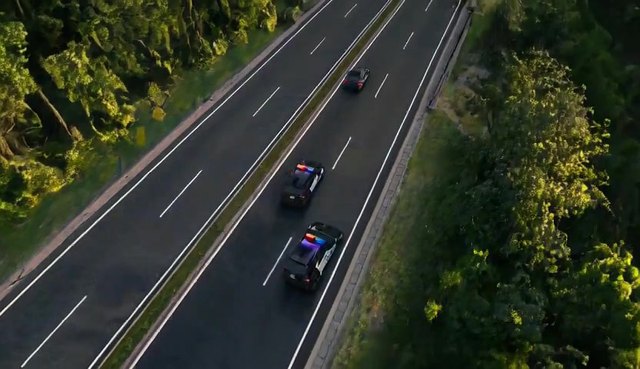}\\[6pt]
    \multicolumn{4}{@{}l@{}}{\small \textbf{(e) Locked-off shot}}\\[2pt]
    \includegraphics[width=.243\textwidth]{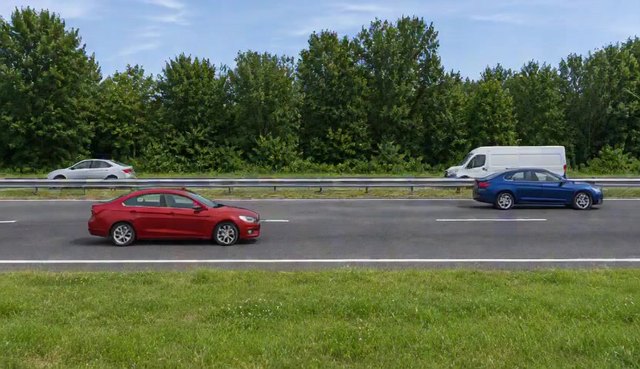} &
    \includegraphics[width=.243\textwidth]{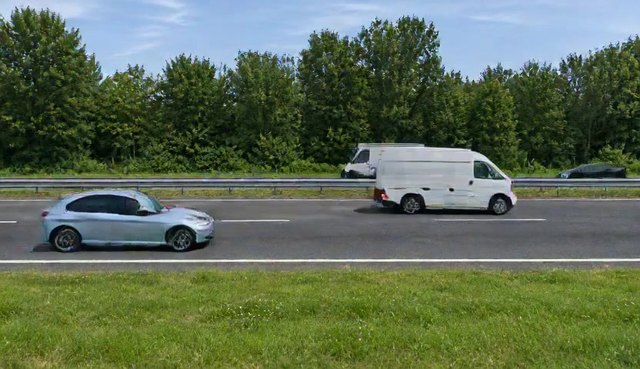} &
    \includegraphics[width=.243\textwidth]{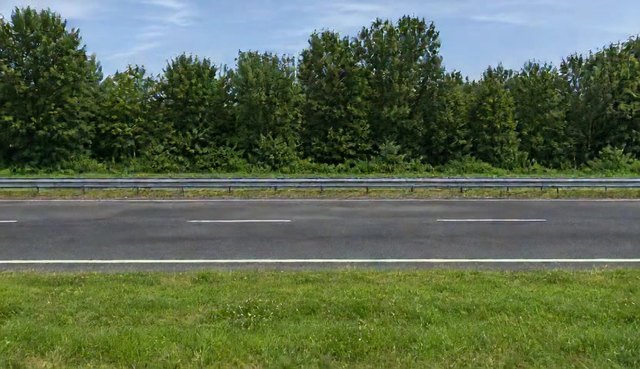} &
    \includegraphics[width=.243\textwidth]{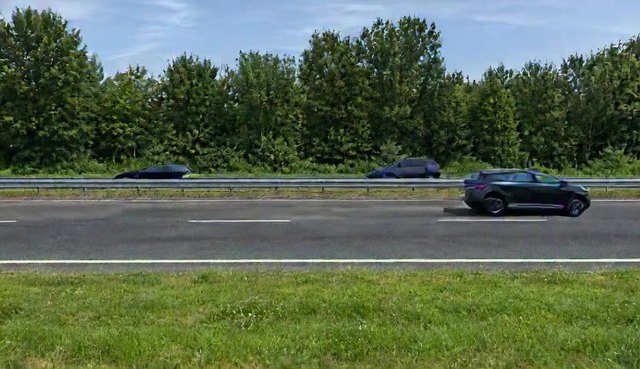}\\[6pt]
  \end{tabular}
  \caption{\textbf{Camera control with 2D boxes: moving cameras and moving subjects.}}
  \label{fig:supp_camera_moving}
\end{figure*}

The video model is not given camera poses. Its conditions are the first frame, the projected 2D boxes, the text prompt, and the entity descriptions, so changes in the boxes over time provide the only cue for camera motion. We show results of filming techniques controlled through 2D boxes in \cref{fig:supp_camera_lens,fig:supp_camera_moving}. The model generates a range of camera moves, including the Hitchcock zoom, and fast-moving scenes such as highway traffic.

\section{Additional Visualizations}
\label{sec:supp_visualizations}

\begin{figure*}[!tp]
  \centering
  \includegraphics[width=.94\textwidth]{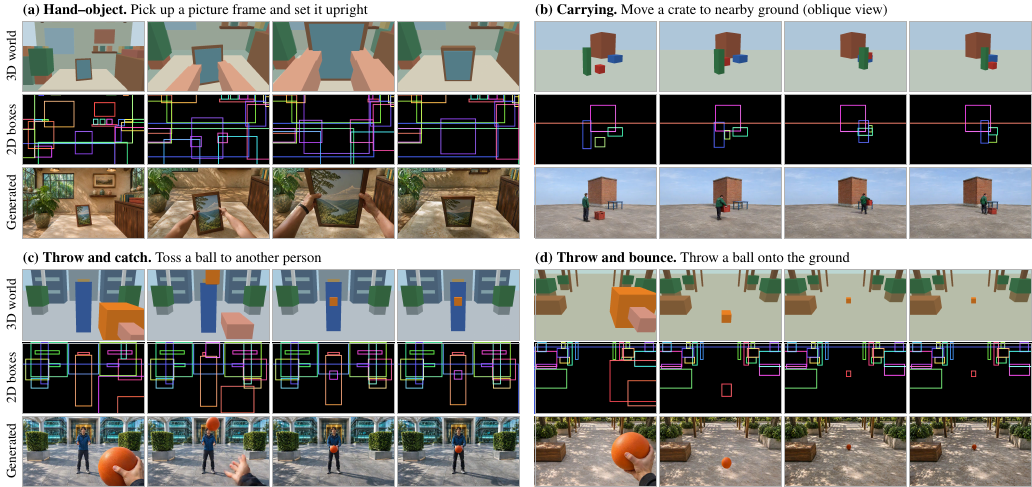}
  \caption{\textbf{Additional visualizations.} Box trajectories guide object manipulation and movement through the scene.}
  \label{fig:supp_qualitative_2}
\end{figure*}

\begin{figure*}[!tp]
  \centering
  \includegraphics[width=.94\textwidth]{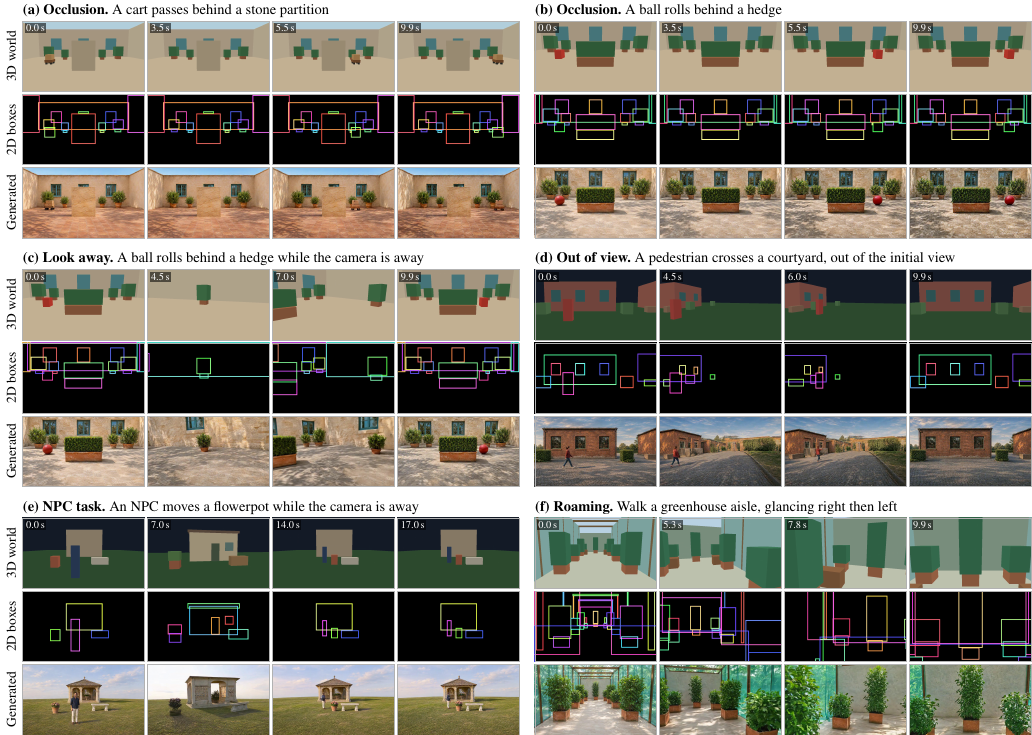}
  \caption{\textbf{Exploration and out-of-sight dynamics.} Rows follow \cref{fig:supp_qualitative_2}. The camera stays fixed in (a) and (b) and turns away and back in (c)--(e). In (f), the four frames show the start, the glances right and left, and the final view. All cases select two generated history blocks by camera pose.}
  \label{fig:supp_qualitative_3}
\end{figure*}

\begin{figure*}[!tp]
  \centering
  \small
  \setlength{\tabcolsep}{2pt}
  \begin{tabular}{@{}cccc@{}}
    0.0\,s & 3.3\,s & 6.6\,s & 9.9\,s \\[5pt]
    \multicolumn{4}{@{}l}{\textbf{Covered walkway, looking right}}\\[2pt]
    \includegraphics[width=.212\textwidth]{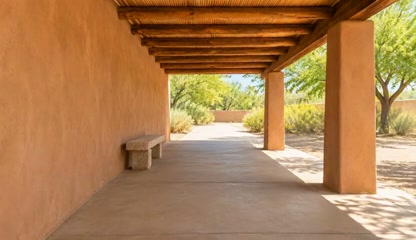} &
    \includegraphics[width=.212\textwidth]{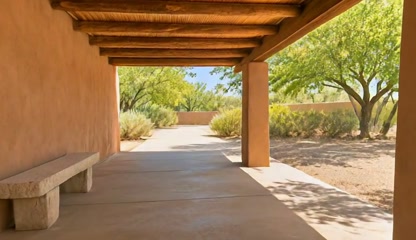} &
    \includegraphics[width=.212\textwidth]{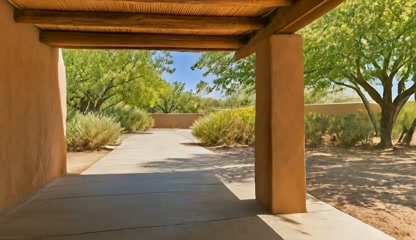} &
    \includegraphics[width=.212\textwidth]{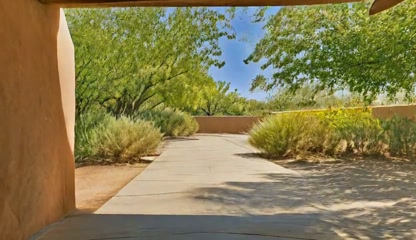}\\[3pt]
    \multicolumn{4}{@{}l}{\textbf{Orchard, walking straight}}\\[2pt]
    \includegraphics[width=.212\textwidth]{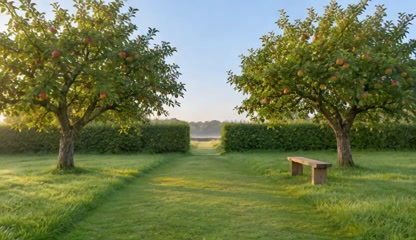} &
    \includegraphics[width=.212\textwidth]{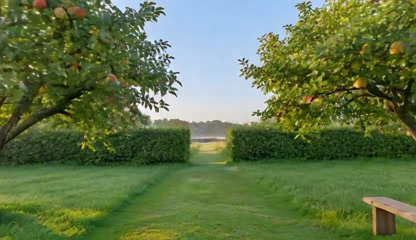} &
    \includegraphics[width=.212\textwidth]{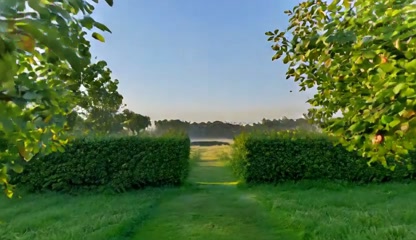} &
    \includegraphics[width=.212\textwidth]{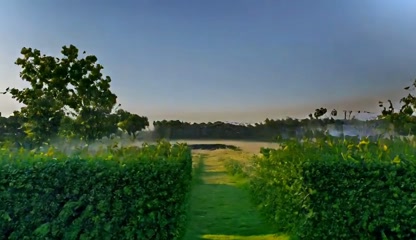}\\[3pt]
    \multicolumn{4}{@{}l}{\textbf{Coastal dunes, walking straight}}\\[2pt]
    \includegraphics[width=.212\textwidth]{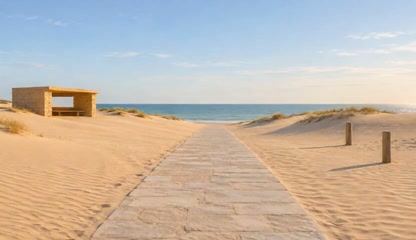} &
    \includegraphics[width=.212\textwidth]{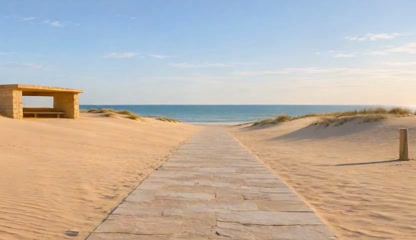} &
    \includegraphics[width=.212\textwidth]{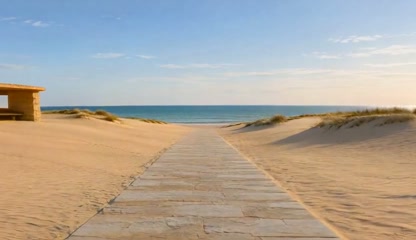} &
    \includegraphics[width=.212\textwidth]{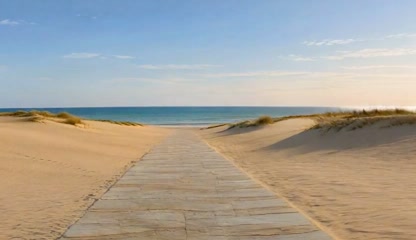}\\[3pt]
    \multicolumn{4}{@{}l}{\textbf{Harbor path, looking left}}\\[2pt]
    \includegraphics[width=.212\textwidth]{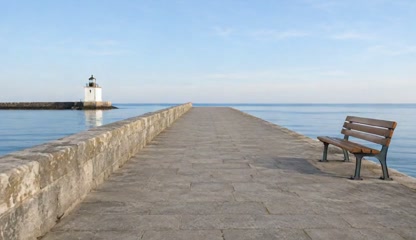} &
    \includegraphics[width=.212\textwidth]{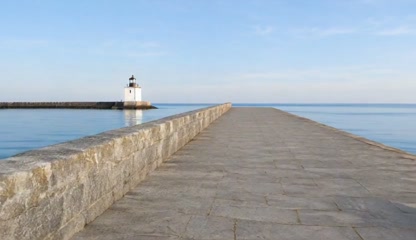} &
    \includegraphics[width=.212\textwidth]{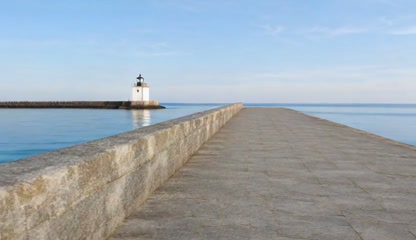} &
    \includegraphics[width=.212\textwidth]{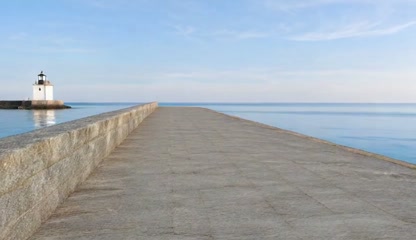}\\[3pt]
    \multicolumn{4}{@{}l}{\textbf{Rock valley trail}}\\[2pt]
    \includegraphics[width=.212\textwidth]{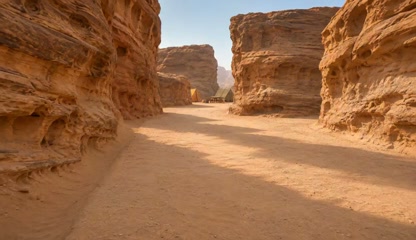} &
    \includegraphics[width=.212\textwidth]{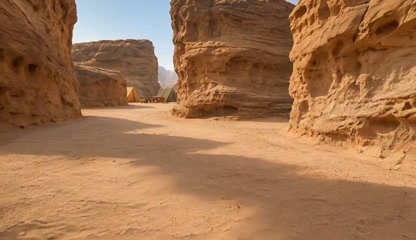} &
    \includegraphics[width=.212\textwidth]{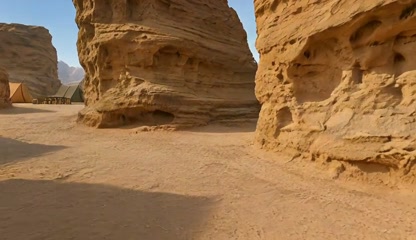} &
    \includegraphics[width=.212\textwidth]{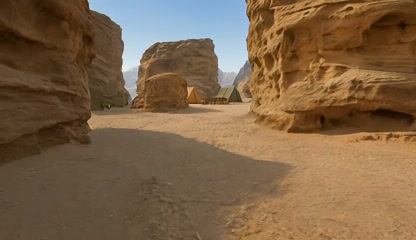}\\[3pt]
    \multicolumn{4}{@{}l}{\textbf{Dune station}}\\[2pt]
    \includegraphics[width=.212\textwidth]{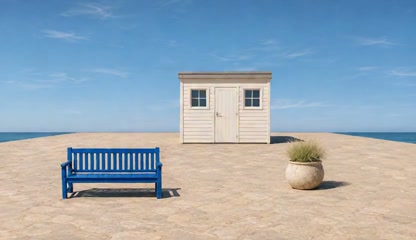} &
    \includegraphics[width=.212\textwidth]{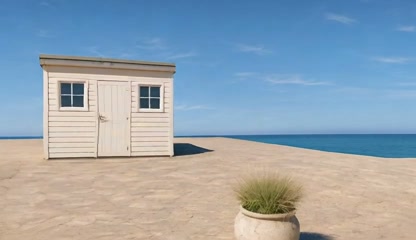} &
    \includegraphics[width=.212\textwidth]{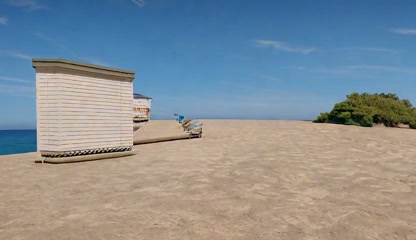} &
    \includegraphics[width=.212\textwidth]{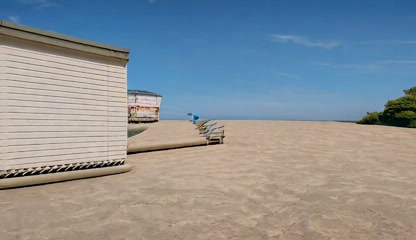}\\[3pt]
    \multicolumn{4}{@{}l}{\textbf{Lakeside park}}\\[2pt]
    \includegraphics[width=.212\textwidth]{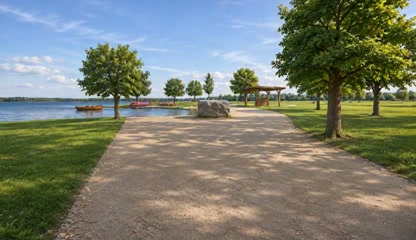} &
    \includegraphics[width=.212\textwidth]{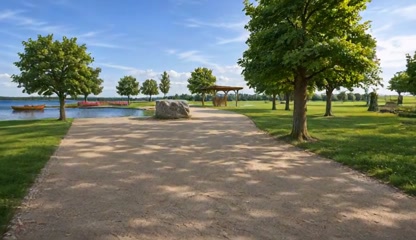} &
    \includegraphics[width=.212\textwidth]{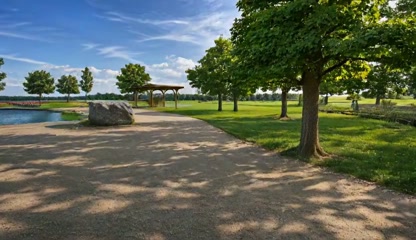} &
    \includegraphics[width=.212\textwidth]{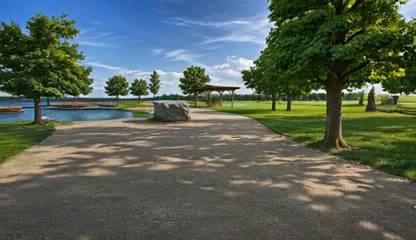}\\[3pt]
  \end{tabular}
  \caption{\textbf{Additional visualizations of roaming generated by JiT-World.}}
  \label{fig:supp_selected_roaming}
\end{figure*}

\begin{figure*}[!tp]
  \centering
  \small
  \setlength{\tabcolsep}{2pt}
  \begin{tabular}{@{}cccc@{}}
    0.0\,s & 3.3\,s & 6.6\,s & 9.9\,s \\[5pt]
    \multicolumn{4}{@{}l}{\textbf{Man approaching a flowerpot}}\\[2pt]
    \includegraphics[width=.212\textwidth]{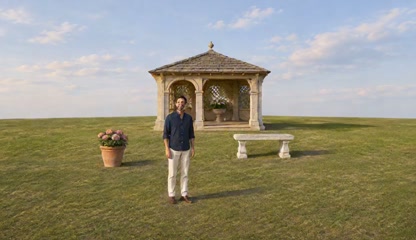} &
    \includegraphics[width=.212\textwidth]{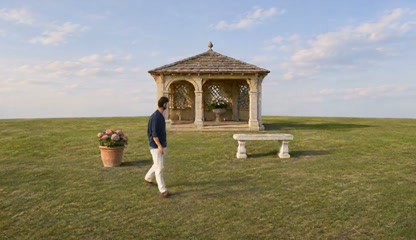} &
    \includegraphics[width=.212\textwidth]{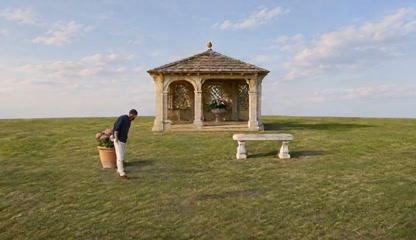} &
    \includegraphics[width=.212\textwidth]{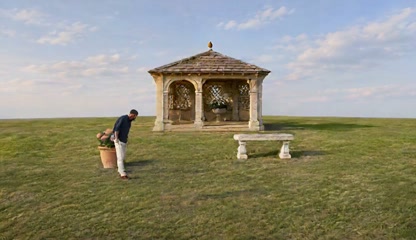}\\[3pt]
    \multicolumn{4}{@{}l}{\textbf{Woman pushing a barrel}}\\[2pt]
    \includegraphics[width=.212\textwidth]{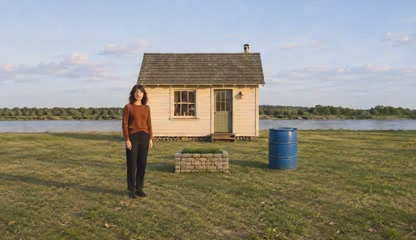} &
    \includegraphics[width=.212\textwidth]{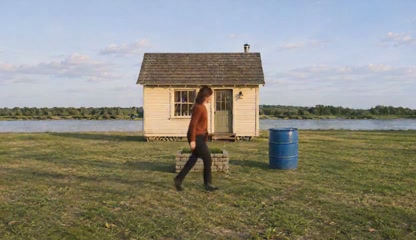} &
    \includegraphics[width=.212\textwidth]{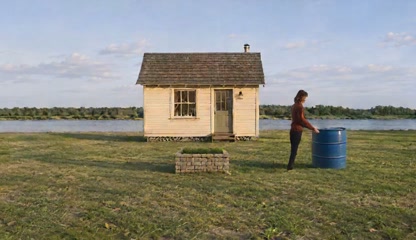} &
    \includegraphics[width=.212\textwidth]{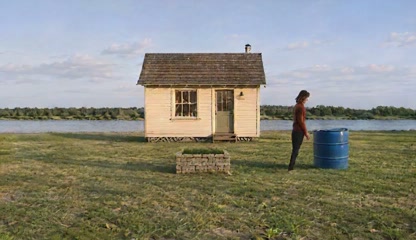}\\[3pt]
    \multicolumn{4}{@{}l}{\textbf{Golden retriever playing with a ball}}\\[2pt]
    \includegraphics[width=.212\textwidth]{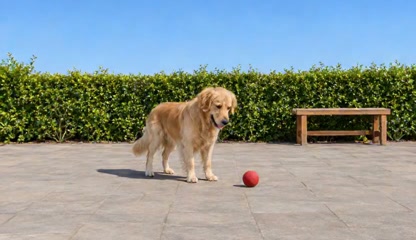} &
    \includegraphics[width=.212\textwidth]{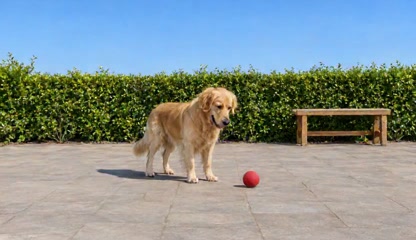} &
    \includegraphics[width=.212\textwidth]{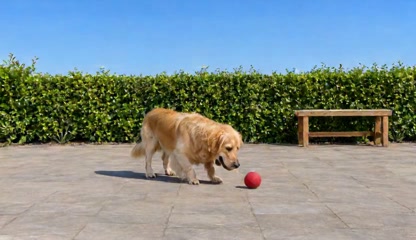} &
    \includegraphics[width=.212\textwidth]{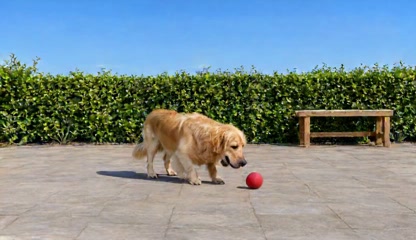}\\[3pt]
    \multicolumn{4}{@{}l}{\textbf{Rabbit eating a carrot}}\\[2pt]
    \includegraphics[width=.212\textwidth]{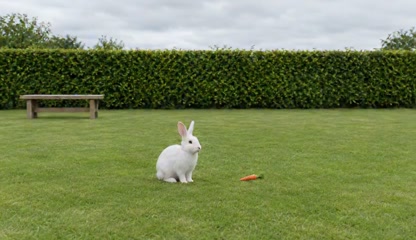} &
    \includegraphics[width=.212\textwidth]{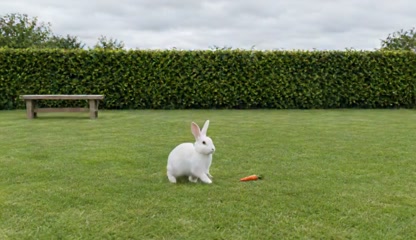} &
    \includegraphics[width=.212\textwidth]{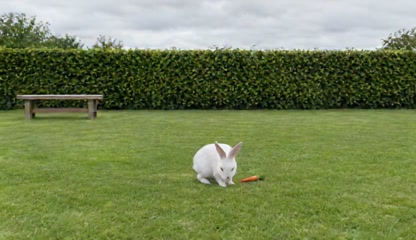} &
    \includegraphics[width=.212\textwidth]{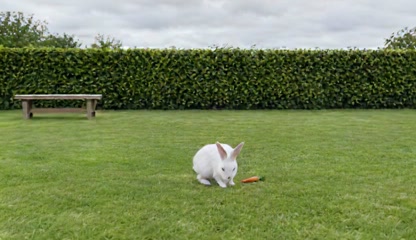}\\[3pt]
    \multicolumn{4}{@{}l}{\textbf{Lamb walking around a feed box}}\\[2pt]
    \includegraphics[width=.212\textwidth]{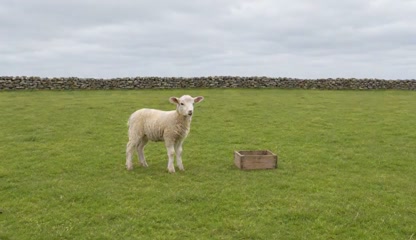} &
    \includegraphics[width=.212\textwidth]{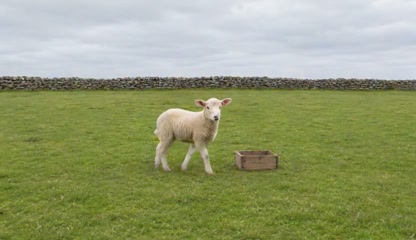} &
    \includegraphics[width=.212\textwidth]{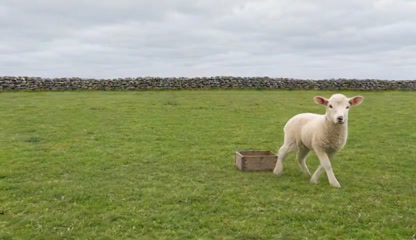} &
    \includegraphics[width=.212\textwidth]{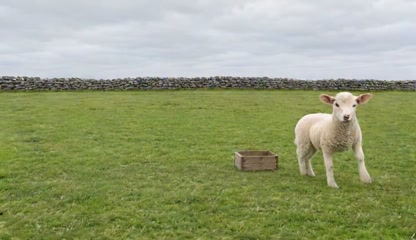}\\[3pt]
    \multicolumn{4}{@{}l}{\textbf{Goat eating from a trough}}\\[2pt]
    \includegraphics[width=.212\textwidth]{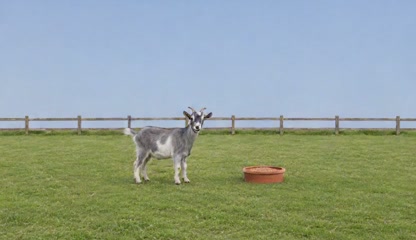} &
    \includegraphics[width=.212\textwidth]{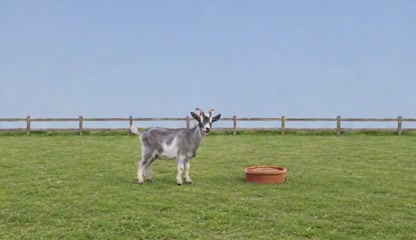} &
    \includegraphics[width=.212\textwidth]{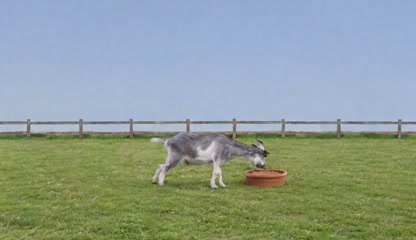} &
    \includegraphics[width=.212\textwidth]{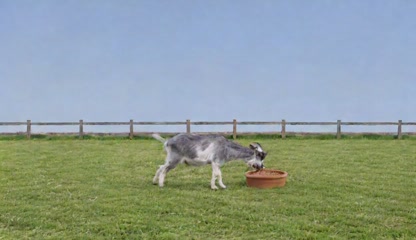}\\[3pt]
  \end{tabular}
  \caption{\textbf{On-screen NPC interactions.} JiT-World supports interactions with scene objects for different types of NPCs.}
  \label{fig:supp_selected_interactions}
\end{figure*}

\begin{figure*}[!tp]
  \centering
  \small
  \setlength{\tabcolsep}{3pt}
  \begin{tabular}{@{}lccc@{}}
    & Before turn (1.0\,s) & Looking away (5.5\,s) & After return (9.9\,s) \\[5pt]
    \multicolumn{4}{@{}l}{\textbf{(a) Lamb walks around a wooden box}}\\[3pt]
    3D world &
    \raisebox{-.5\height}{\includegraphics[width=.258\textwidth]{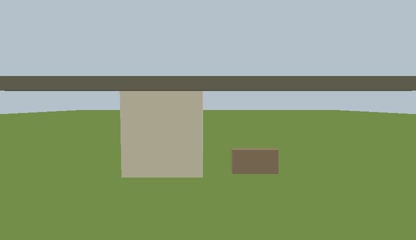}} &
    \raisebox{-.5\height}{\includegraphics[width=.258\textwidth]{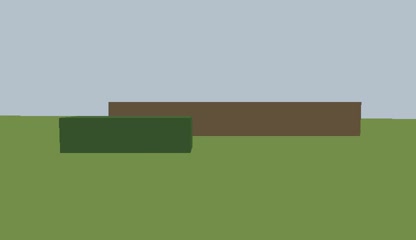}} &
    \raisebox{-.5\height}{\includegraphics[width=.258\textwidth]{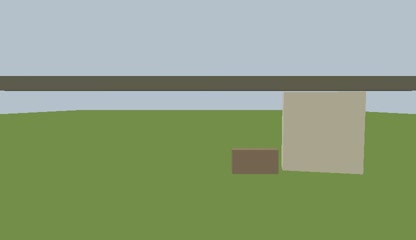}}\\[2pt]
    2D boxes &
    \raisebox{-.5\height}{\includegraphics[width=.258\textwidth]{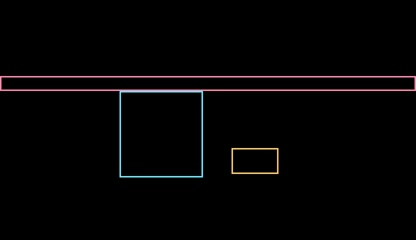}} &
    \raisebox{-.5\height}{\includegraphics[width=.258\textwidth]{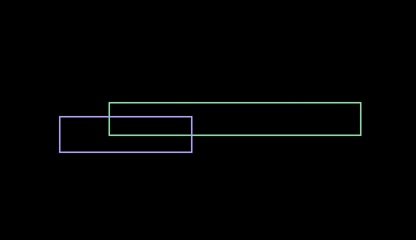}} &
    \raisebox{-.5\height}{\includegraphics[width=.258\textwidth]{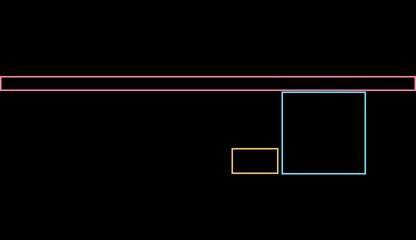}}\\[2pt]
    Generated &
    \raisebox{-.5\height}{\includegraphics[width=.258\textwidth]{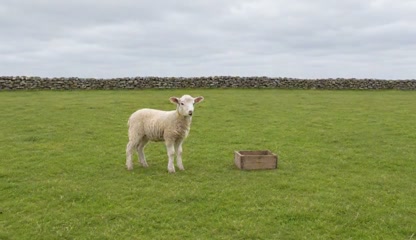}} &
    \raisebox{-.5\height}{\includegraphics[width=.258\textwidth]{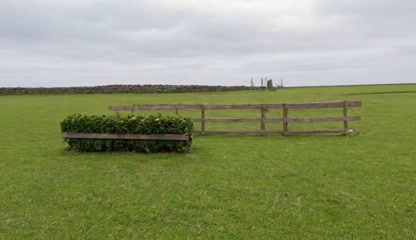}} &
    \raisebox{-.5\height}{\includegraphics[width=.258\textwidth]{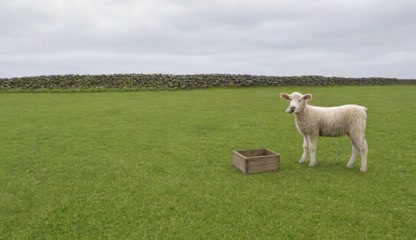}}\\[2pt]
    \multicolumn{4}{@{}l}{\textbf{(b) Cat nudges a ball}}\\[3pt]
    3D world &
    \raisebox{-.5\height}{\includegraphics[width=.258\textwidth]{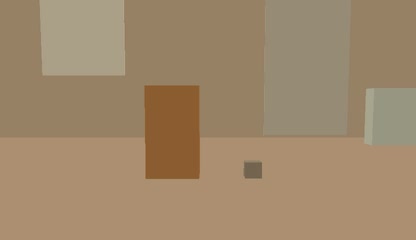}} &
    \raisebox{-.5\height}{\includegraphics[width=.258\textwidth]{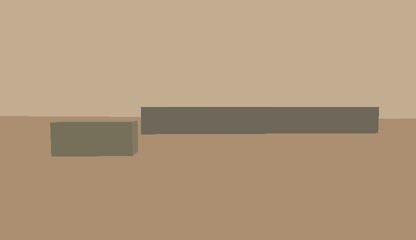}} &
    \raisebox{-.5\height}{\includegraphics[width=.258\textwidth]{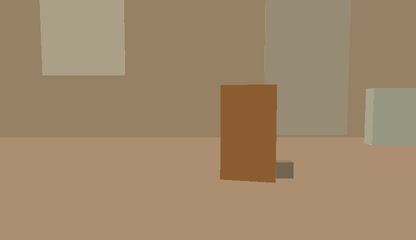}}\\[2pt]
    2D boxes &
    \raisebox{-.5\height}{\includegraphics[width=.258\textwidth]{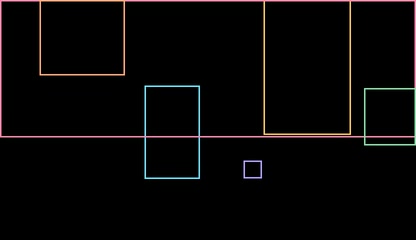}} &
    \raisebox{-.5\height}{\includegraphics[width=.258\textwidth]{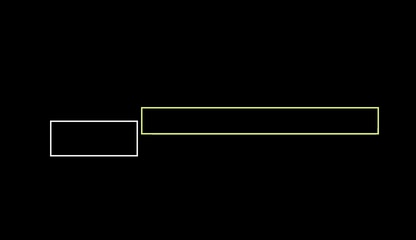}} &
    \raisebox{-.5\height}{\includegraphics[width=.258\textwidth]{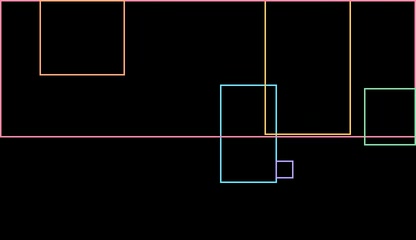}}\\[2pt]
    Generated &
    \raisebox{-.5\height}{\includegraphics[width=.258\textwidth]{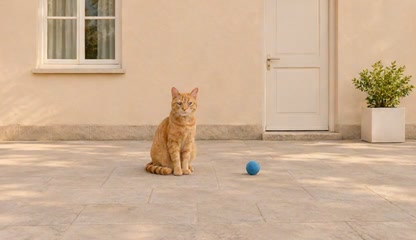}} &
    \raisebox{-.5\height}{\includegraphics[width=.258\textwidth]{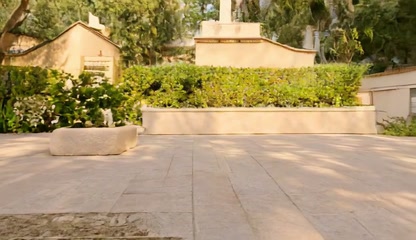}} &
    \raisebox{-.5\height}{\includegraphics[width=.258\textwidth]{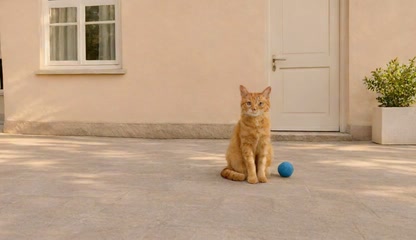}}\\[2pt]
  \end{tabular}
  \caption{\textbf{Off-screen NPC interactions.} The camera turns to a side view and then returns. The lamb reappears on the other side of the wooden box, and the cat and ball appear at updated positions.}
  \label{fig:supp_selected_offscreen}
\end{figure*}

Figures~\ref{fig:supp_qualitative_2} and~\ref{fig:supp_qualitative_3} show additional visualizations alongside the 3D box world and projected 2D boxes. Figures~\ref{fig:supp_selected_roaming}, \ref{fig:supp_selected_interactions}, and~\ref{fig:supp_selected_offscreen} provide further examples of roaming, on-screen NPC interactions, and off-screen NPC interactions, respectively. We believe JiT-World offers a promising approach to just-in-time world modeling, with coding agents building and updating open-ended worlds on demand.

\clearpage

\end{document}